\def\preprintmode{}
\documentclass[amt, manuscript]{copernicus}
\usepackage{siunitx}
\usepackage{booktabs}
\usepackage{graphicx}
\usepackage{amsmath}
\usepackage{amssymb}
\usepackage{xcolor}
\usepackage{tikz}
\usepackage{placeins}
\usepackage{float}
\usetikzlibrary{arrows.meta,backgrounds,calc,fit,positioning}
\usepackage[normalem]{ulem}
\DeclareRobustCommand{\rev}[1]{\uline{#1}}
\newcommand{\authortodo}[1]{\textcolor{red}{[TODO: #1]}}
\makeatletter
\patchcmd{\bibsection}{\if@manuscript\newpage\fi}{}{}{\PackageError{heleosat}{Could not remove the forced bibliography page break}{}}
\makeatother

\definecolor{heleoInk}{HTML}{1F2D3A}
\definecolor{heleoBlue}{HTML}{2F6690}
\definecolor{heleoCyan}{HTML}{2A9D8F}
\definecolor{heleoSun}{HTML}{E9B949}
\definecolor{heleoOrange}{HTML}{E76F51}
\definecolor{heleoGreen}{HTML}{5E8C61}
\definecolor{heleoPaper}{HTML}{F7F9FB}
\definecolor{heleoLine}{HTML}{A8B3BE}

\graphicspath{{figures/camera_ready/}{figures/}}
\begin{document}
\ifdefined\preprintmode\nolinenumbers\renewcommand{\makeLineNumber}{}\DeclareRobustCommand{\rev}[1]{#1}\renewcommand{\authortodo}[1]{}\fi

\title{HeLEOsat: Estimating Surface Solar Irradiance from Low-Earth Orbit Satellite Observations}

\Author[1]{Lot E.}{van Neerbos}
\Author[2]{Max}{Aragon}
\Author[2]{Jose}{Gomez}
\Author[3,4]{Quentin}{Paletta}
\Author[3]{Peter}{Naylor}
\Author[5]{Johannes}{Happich}
\Author[6,7]{Angela}{Meyer}
\Author[1]{Martin}{van Gijzen}

\affil[1]{Delft Institute of Applied Mathematics, Delft University of Technology, Delft, the Netherlands}
\affil[2]{Mines Paris, Universit\'e PSL, Centre Observation Impacts Energie (O.I.E.), 06904 Sophia Antipolis, France}
\affil[3]{$\Phi$-lab, ESRIN, European Space Agency, Frascati, Italy}
\affil[4]{Climate Office, ECSAT, European Space Agency, Harwell, United Kingdom}
\affil[5]{Institute for Tropospheric Research, Leipzig, Germany}
\affil[6]{Department of Geoscience and Remote Sensing, Delft University of Technology, Delft, the Netherlands}
\affil[7]{School of Engineering and Computer Science, Bern University of Applied Sciences, 2501 Biel, Switzerland}
\equalcontrib{1,2,3}

\runningtitle{Surface solar irradiance from low-Earth orbit}
\runningauthor{van Neerbos et al.}
\correspondence{Lot E. van Neerbos}

\maketitle


\begin{abstract}
Surface solar irradiance is currently measured by pyranometers at single points, estimated from geostationary satellites on kilometre-scale grids, or mapped locally from all-sky imagers whose maps are calibrated and validated against point measurements only. Decametre-scale shortwave radiation maps derived from Low-Earth orbit (LEO) satellite imagery could fill this gap by providing a spatially resolved reference for super-resolving geostationary products and enhancing irradiance maps from all-sky camera networks. We present HeLEOsat, \rev{to our knowledge the first method to derive surface solar irradiance maps from LEO imagery that resolve individual clouds and their shadows at decametre scale,} and evaluate its Sentinel-2 implementation on a \mbox{\SI{10}{\metre}} grid. We combine a reflectance-derived cloud index, neural-network cloud detection, cloud-height estimates, and solar--satellite geometry to modulate clear-sky global horizontal irradiance (GHI). Over 290 overpasses at the Baseline Surface Radiation Network (BSRN) station in Palaiseau, France, mean bias is \mbox{\SI{47.1}{\watt\per\metre\squared}}, root-mean-square error (RMSE) is \mbox{\SI{112.3}{\watt\per\metre\squared}}, and Pearson correlation is 0.94. On the same pairs, the CAMS Radiation Service has similar RMSE and correlation (\mbox{\SI{106.0}{\watt\per\metre\squared}}, 0.93) but a smaller bias. Against 2082 native-pixel observations from the dense PyrNet pyranometer network at Lindenberg, Germany, HeLEOsat gives RMSE \mbox{\SI{191.4}{\watt\per\metre\squared}} and correlation 0.81, better than CAMS (\mbox{\SI{259.2}{\watt\per\metre\squared}}, 0.68), but a median within-scene correlation of only 0.36. HeLEOsat thus matches established satellite retrievals between overpasses at much finer sampling, but does not yet reliably resolve local cloud-shadow contrasts. Cloud-height and variability diagnostics attribute this to shadow placement, sampling mismatch, and missing three-dimensional radiative effects, which define the priorities for improvement. HeLEOsat provides an evaluated, physically interpretable basis for using decametre-scale LEO imagery as a spatial constraint in solar monitoring and forecasting systems that combine satellites and all-sky imagers.
\end{abstract}

\section{Introduction}
\label{sec:introduction}

Solar photovoltaic production is sensitive to cloud structures as small as tens of metres, which pass over a plant within minutes or less. This variability matters for distributed solar-power management, ramp detection, and the validation of short-term irradiance forecasts \mbox{\citep{Paletta2023}}. Geostationary sensors observe cloud fields frequently but too coarsely to resolve many local shadows. Meteosat Second Generation (MSG) with the Spinning Enhanced Visible and Infrared Imager (SEVIRI), for example, observes Europe and Africa every \mbox{\SI{15}{\minute}} with kilometre-scale ground footprints \mbox{\citep{Schmetz2002}}. The Copernicus Atmosphere Monitoring Service (CAMS) Radiation Service derives surface solar radiation from such observations, but its maps do not resolve small cloud edges and shadows \mbox{\citep{Qu2017, CAMSGuide2021}}. The same holds for other widely used satellite-derived datasets, such as SARAH-3 on a \mbox{\SI{0.05}{\degree}} grid \mbox{\citep{Pfeifroth2024}} and the NSRDB on a \mbox{\SI{4}{\kilo\metre}} grid \mbox{\citep{Sengupta2018}}. Over France, MSG pixels have ground footprints of roughly \mbox{\SI{4}{\kilo\metre}} by \mbox{\SI{6}{\kilo\metre}} \mbox{\citep{Verbois2023}}. Worldwide validations against ground stations quantify the accuracy of such products at hourly scales \mbox{\citep{YangBright2020}}, but by construction cannot assess variability below the pixel size. Machine-learning retrievals from geostationary imagery now match or outperform physical Heliosat-type methods \mbox{\citep{Verbois2023, Schuurman2025}}, and exploiting the spatial context of neighbouring pixels further reduces errors \mbox{\citep{Becquet2026}}. Recent retrievals also exploit spatio-temporal neighbourhoods with deep learning \mbox{\citep{Song2025}}, optimized band combinations with multi-spatial-scale mapping \mbox{\citep{Li2026}}, and new estimation schemes for Fengyun-2 \mbox{\citep{Yang2026}}. The new Meteosat Third Generation imager reaches \mbox{\SI{1}{\kilo\metre}} in most visible channels and \mbox{\SI{0.5}{\kilo\metre}} in its high-resolution channel \mbox{\citep{Holmlund2021}}, and Fengyun-4A imagery supports sub-kilometre retrievals \mbox{\citep{Huang2023}}. Even these higher resolution products remain one to two orders of magnitude coarser than the shadows of small cumulus clouds.

At the other end of the scale range, all-sky imagers (ASIs) resolve individual clouds within a few kilometres of the camera and are used for minute-scale nowcasting, increasingly with deep learning \mbox{\citep{Paletta2022, Paletta2023, Nie2024}}. Shadow cameras and networks of sky imagers extend this coverage to spatial irradiance maps \mbox{\citep{Kuhn2017, Chu2022}}, up to a regional network of 29 imagers covering about \mbox{\SI{110}{\kilo\metre}} by \mbox{\SI{100}{\kilo\metre}} \mbox{\citep{Blum2022, Schmidt2025}}, and ASI-derived maps can be blended with satellite nowcasts \mbox{\citep{Straub2024}}. These maps are, however, calibrated and validated against a limited number of point pyranometers, so their spatial structure between stations is not independently verified. Dense pyranometer networks sample spatial variability directly \mbox{\citep{Madhavan2016, Witthuhn2026}}, but only during dedicated campaigns and over areas of about ten kilometres. Surface solar irradiance is thus observed by pyranometers at points, estimated from geostationary satellites at kilometre scale, and mapped locally from ASIs. No current observing system provides decametre-scale irradiance fields over tens of kilometres that could serve as an independent spatial reference.

Heliosat cloud-index methods convert satellite reflectance into a clearness index that modulates clear-sky irradiance \mbox{\citep{Rigollier2004, Lefevre2013}}. They have been applied mainly to geostationary imagery, and recent work has improved their spatial detail using MSG high-resolution visible observations and corrections for parallax and shadows \mbox{\citep{Deneke2021, Romano2018}}. Low-Earth-orbit (LEO) optical imagery offers a complementary path. For instance, Sentinel-2 provides visible and near-infrared bands at \mbox{\SIrange{10}{60}{\metre}} resolution, but only at overpasses several days apart \mbox{\citep{Drusch2012}}. \mbox{\citep{Ma2023}} estimated all-sky surface net shortwave radiation at 20–30 m resolution from Landsat 8 and Sentinel-2 top-of-atmosphere data, focusing on topographic effects in mountainous terrain for land-surface energy-budget studies. Their retrieval targets the radiation absorbed by the surface rather than GHI, and does not use cloud heights to relocate cloud attenuation from the apparent cloud position to the surface shadow. The MODIS MCD18 product likewise provides downward shortwave radiation from LEO observations, but on a \mbox{\SI{5}{\kilo\metre}} grid that does not resolve individual clouds \mbox{\citep{Wang2020}}. To our knowledge, LEO imagery has not yet been used to retrieve surface solar irradiance maps that resolve individual clouds and their shadows for solar energy applications.

To bridge this gap, we introduce HeLEOsat, a Heliosat-type method that derives surface solar irradiance maps at decametre scale from LEO imagery. Projecting cloud attenuation to the shadow location is not new in itself: parallax and shadow corrections are applied to geostationary imagery \mbox{\citep{Deneke2021, Romano2018}}, but there the pixels are too large to resolve individual cumulus clouds. HeLEOsat combines this projection with stereo cloud heights retrieved at the native resolution of the LEO imagery, so that the attenuation of each cloud is moved from its apparent position in the image to its surface shadow before conversion to irradiance. We apply it here to Sentinel-2, but other optical missions such as Landsat could be used after sensor-specific calibration and validation. In practice, no single LEO mission resolves the minute-scale evolution of a cloud field. However, sparse snapshots can constrain spatial structure. Such maps provide a new type of spatial reference. They could be used to super-resolve geostationary irradiance fields, to validate irradiance maps derived from all-sky imagers beyond the pyranometer locations, and as training targets for models that predict irradiance maps directly from sky images \mbox{\citep{paletta_bluemirror_2026}}. In turn, this would support continuous high-resolution monitoring and short-range forecasting \mbox{\citep{nie_solarbench_2026}}. These applications are prospective and are not validated here.

In this study, we evaluate both the agreement between overpasses and the spatial information within individual scenes, because a high correlation pooled across overpasses need not imply correct contrasts between nearby locations. A BSRN station at Palaiseau provides the long-term reference, and a dense pyranometer network at Lindenberg tests simultaneous local differences. At both sites, CAMS all-sky GHI is evaluated on the same pairs. Moreover, Cloudnet profiles and scale-dependent diagnostics help separate cloud-height, radiative, and sampling limitations.

Section 2 of the paper describes the data used in this work, Section 3 details the HeLEOsat retrieval, and Section 4 the validation methodology. Sections 5 to 7 present the results, discussion, and conclusions. Appendices A to E give implementation details and supporting diagnostics.

The main contributions of this study are:
\begin{enumerate}
\item A Heliosat-type retrieval of surface solar irradiance maps from LEO imagery that resolves individual clouds and their shadows at decametre scale, in which stereo cloud heights and solar--satellite geometry are used to project cloud attenuation from the apparent cloud position to its surface shadow.
\item A Sentinel-2 implementation on a \mbox{\SI{10}{\metre}} grid, evaluated against BSRN observations at Palaiseau over 290 overpasses by Cloudnet cloud regime and compared with CAMS all-sky GHI on the same pairs.
\item An evaluation against a dense pyranometer network at native pixel resolution, which separates agreement between overpasses from agreement between locations within a scene.
\item An independent assessment of the stereo cloud heights, including a simultaneous two-station test of within-scene height contrast.
\item Spectral, frozen-advection, and matching-scale diagnostics that identify which error sources limit the interpretation of decametre-scale irradiance maps.
\end{enumerate}

\section{Data and study domain}
\label{sec:data}

\subsection{Study sites and HeLEOsat products}
\label{sec:site}

The long-term reference for atmospheric observations used in this work is the Palaiseau station, France (\SI{48.713}{\degree} N, \SI{2.208}{\degree} E), at the Site Instrumental de Recherche par T\'el\'ed\'etection Atmosph\'erique (SIRTA) observatory \citep{Haeffelin2005}. The selected Sentinel-2 tile covers the Saclay area on a \SI{10}{\metre} grid with \num{10980} rows and columns. The archive contains \num{777} acquisitions from 3 January 2021 to 30 December 2025. HeLEOsat GHI and the auxiliary stereo cloud-height estimates are sampled on this grid. Throughout the paper, Palaiseau denotes the station and SIRTA the observatory. SIRTA, operated by the Institut Pierre-Simon Laplace (IPSL), was chosen because it co-locates a BSRN radiation station with continuous Cloudnet cloud profiling, such that GHI errors can be stratified by independently observed cloud regime and cloud height at the same site. Furthermore, its mid-latitude, frequently cloudy climate provides many broken, overcast, and multi-layer cases that can be used to evaluate the performance of the method in diverse weather conditions. The data used in this study are listed in Table~\ref{tab:data-inventory}.

\begin{table}[!htbp]
	\caption{Data inventory used for retrieval and validation. References identify the product, method, or network denoted by each source name.}
	\label{tab:data-inventory}
	\centering
	\small
	\begin{tabular}{lll}
		\toprule
		Source & Quantity & Sampling \\
		\midrule
		Sentinel-2 L1C \mbox{\citep{Drusch2012}} & TOA reflectance & \mbox{\SI{10}{\metre}} grid, per overpass \\
		HeLEOsat (this study) & GHI & \SI{10}{\metre} grid, per overpass \\
		Stereo retrieval \mbox{\citep{Krauss2021, BornePons2026}} & Cloud height & \SI{10}{\metre} grid, per overpass \\
		SEnSeIv2 \mbox{\citep{Francis2024}} & Cloud mask & \mbox{\SI{100}{\metre}} cells, per overpass \\
		CAMS McClear \mbox{\citep{Lefevre2013}} & Clear-sky GHI & regional grid, \SI{15}{\minute} \\
		CAMS all-sky \mbox{\citep{Qu2017}} & GHI (comparison) & point, \mbox{\SI{1}{\minute}} \\
		BSRN Palaiseau \mbox{\citep{Driemel2018, Haeffelin2005}} & GHI & point, \SI{1}{\minute} \\
		Cloudnet Classification \mbox{\citep{Illingworth2007, Hogan2009}} & Class, CBH, CTH & profile, \SI{30}{\second} \\
		Cloudnet Categorize \mbox{\citep{Illingworth2007, Hogan2009}} & Horizontal wind & model grid, hourly \\
		PyrNet C3SAR \mbox{\citep{Madhavan2016, Witthuhn2026}} & GHI & 45 stations, \SI{1}{\hertz} \\
		\bottomrule
	\end{tabular}
\end{table}

The long-term GHI evaluation uses a single BSRN station because every HeLEOsat site requires an archive of Sentinel-2 acquisitions over the same tile to define the per-pixel reflectance envelope in {Eq.~(\ref{eq:cloud-index})}, together with stereo cloud heights and cloud masks for every acquisition. Producing these inputs is the main computational cost of the method. A multi-year archive overlapping the BSRN record was processed for the Saclay tile only, whereas the Lindenberg products cover the 2026 campaign period. Lindenberg also hosts a BSRN station, but the dense PyrNet network provides the more stringent test of spatial structure there.
Extending the archive-based evaluation to additional BSRN stations in other climates is an objective of future work ({Sect.~\ref{sec:conclusions}}). Overall, a single long-term station tests agreement between overpasses, whereas the Lindenberg study area addresses the spatial structure within a scene.

The Lindenberg area in Germany, was chosen because it hosted the densest available network of ground irradiance observations during the study period. The Lindenberg Meteorological Observatory -- Richard A{\ss }mann Observatory of the German Meteorological Service (DWD) operates Cloudnet instrumentation both at Lindenberg and at its Falkenberg boundary-layer field site. During the 2026 C3SAR campaign, the Leibniz Institute for Tropospheric Research (TROPOS) additionally deployed the PyrNet pyranometer network between the two sites ({Sect.~\ref{sec:reference-data}}). This combination makes it possible to test both within-scene GHI differences between many nearby stations and simultaneous cloud-height differences between two vertically pointing profilers.
The independent study area around Lindenberg comprises 69 Sentinel-2 acquisitions on 57 dates from the 2nd of April to the 26th of July 2026. Every scene is cropped to the same approximately \SI{30}{\kilo\metre}-square grid at \SI{10}{\metre} spacing. The Lindenberg Cloudnet instruments are at \SI{52.208}{\degree} N, \SI{14.118}{\degree} E and \SI{104}{\metre} altitude. The Falkenberg instruments are at \SI{52.16796}{\degree} N, \SI{14.11469}{\degree} E and \SI{73}{\metre} altitude. The sites are separated by \SI{4.46}{\kilo\metre} and both lie inside every crop. {Table~\ref{tab:instruments}} summarizes the ground instruments used at both study areas. The GHI comparison uses the 47 acquisitions between 22 April and 19 July 2026 with simultaneous observations from the PyrNet pyranometer network (Section 2.3). All ground comparisons use the acquisition time recorded in the Sentinel-2 tile metadata (Appendix~\ref{app:implementation}).

\begin{table}[!htbp]
	\caption{Ground instruments used in this study. Coordinates are in decimal degrees, and altitudes are above mean sea level.}
	\label{tab:instruments}
	\centering
	\begin{tabular}{llllll}
		\toprule
		Instrument & Site & Lat., Lon. & Alt. (m) & Operator & Use \\
		\midrule
		BSRN thermopile pyranometer & Palaiseau (SIRTA) & 48.713, 2.208 & 156 & IPSL & GHI, 2021--2022 \\
		Cloudnet (cloud radar, lidar, MWR) & Palaiseau (SIRTA) & 48.713, 2.208 & 156 & IPSL & Regime, CTH, wind \\
		Cloudnet (cloud radar, lidar, MWR) & Lindenberg & 52.208, 14.118 & 104 & DWD & CTH \\
		Cloudnet (cloud radar, lidar, MWR) & Falkenberg & 52.168, 14.115 & 73 & DWD & CTH \\
		PyrNet, 45 photodiode pyranometers & Lindenberg--Falkenberg & {\(\approx\)}\mbox{\SI{10}{\kilo\metre}}{\(\times\)}\mbox{\SI{12}{\kilo\metre}} area & -- & TROPOS & GHI, 2026 \\
		\bottomrule
	\end{tabular}
\end{table}

\subsection{Satellite and clear-sky data}
\label{sec:satellite-data}

Sentinel-2 Level-1C imagery provides the optical input for observing clouds. More specifically, Band 2 reflectance at \SI{490}{\nano\metre} is used to derive the cloud index because clouds have high contrast in the blue band relative to many land surfaces. Moreover, the MultiSpectral Instrument acquires its bands with short time offsets, enabling stereo-based cloud-height estimation. Clouds are detected using SEnSeIv2, a sensor-independent neural-network segmentation model \citep{Francis2024}. Its Sentinel-2 application uses multispectral observations to distinguish clear surface, thin cloud, thick cloud, and shadow.

The clear-sky irradiance baseline is taken from the CAMS Radiation Service at 15-minute cadence. The evaluated products select the nearest available field after rounding the Sentinel-2 acquisition time to 15 minutes, then spatially interpolate it to the satellite grid. This is a finite-interval clear-sky estimate, not an instantaneous irradiance observation at the overpass. The temporal approximation and data conventions are described in Appendix~\ref{app:implementation}. The field of clear-sky irradiance varies smoothly across a tile, and the fine-scale structure of the retrieved GHI is supplied by the cloud and shadow terms. To conduct a comparison, all-sky GHI from the CAMS Radiation Service (version 4.6), which is derived from Meteosat observations \mbox{\citep{Qu2017, CAMSGuide2021}}, is retrieved at 1-minute resolution for the Palaiseau station and for each PyrNet station. It is not used by HeLEOsat method and is matched to the ground observations as described in Appendix~\ref{app:implementation}.

\subsection{Ground reference data}
\label{sec:reference-data}

GHI validation uses the SIRTA BSRN pyranometer record, available at 1 min cadence with quality-control flags \citep{Driemel2018}. Samples failing the BSRN physically possible or extremely rare GHI tests are excluded. The BSRN overlap with the HeLEOsat archive is 3 January 2021 to 31 December 2022, and this interval is used for GHI validation. Cloud-state classification and cloud-height validation use Cloudnet products at Palaiseau. The Cloudnet Classification product provides target classification, cloud-base height (CBH), and cloud-top height (CTH) at 30 s resolution. The Cloudnet Categorize product provides model wind components on a model-time and model-height grid, used for the Taylor diagnostics \citep{Illingworth2007, Hogan2009}. Cloud-height validation uses the full 2021--2025 satellite period because the Cloudnet record extends across the full range.

PyrNet is a dense network of silicon-photodiode pyranometers designed to resolve spatial irradiance variability \citep{Madhavan2016}. During the April--September 2026 Cloud 3D Structure and Radiation (C3SAR) campaign, 45 instruments were deployed over an approximately \(\SI{10}{\kilo\metre}\times\SI{12}{\kilo\metre}\) area around Lindenberg and Falkenberg. We use preliminary Level-1b GHI at \SI{1}{\hertz}, excluding samples that fail quality control by the data provider. Data availability and these exclusions leave 43--45 valid station observations per selected overpass. This range does not describe the deployed network size. The independent cloud-height test uses the Cloudnet Classification products at Lindenberg and Falkenberg and retains only cloud tops marked reliable.

\section{HeLEOsat GHI retrieval}
\label{sec:retrieval}

\subsection{Workflow overview}
\label{sec:workflow}

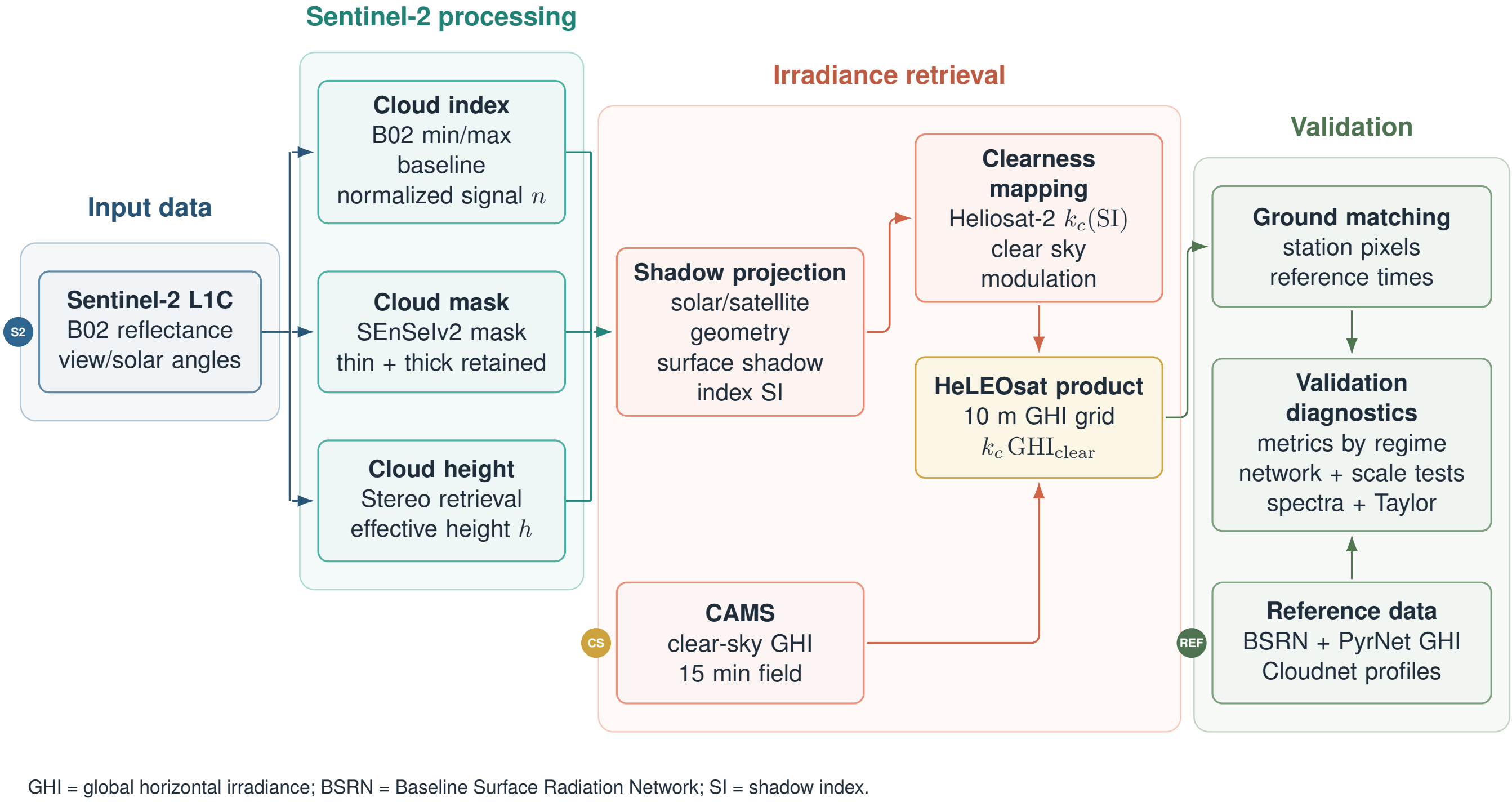
\begin{figure}[!htbp]
\centering
\resizebox{\textwidth}{!}{%
\begin{tikzpicture}[
  font=\sffamily\linespread{1}\fontsize{10}{12}\selectfont,
  card/.style={
    rounded corners=4pt,
    draw=heleoLine,
    line width=0.72pt,
    fill=white,
    align=center,
    inner xsep=6pt,
    inner ysep=6pt,
    minimum height=1.70cm,
    text=heleoInk
  },
  inputcard/.style={card, draw=heleoBlue!78, fill=heleoBlue!7, text width=2.70cm},
  processcard/.style={card, draw=heleoCyan!82, fill=heleoCyan!8, text width=3.05cm},
  retrievalcard/.style={card, draw=heleoOrange!82, fill=heleoOrange!8, text width=3.05cm},
  productcard/.style={card, draw=heleoSun!90!black, fill=heleoSun!13, text width=3.05cm},
  validcard/.style={card, draw=heleoGreen!82, fill=heleoGreen!9, text width=3.50cm},
  supportcard/.style={card, text width=3.50cm},
  stage/.style={font=\sffamily\linespread{1}\bfseries\fontsize{11}{13}\selectfont, text=#1!82!black, anchor=south},
  badge/.style={circle, minimum size=0.42cm, inner sep=0pt, font=\sffamily\bfseries\tiny, text=white},
  group/.style={rounded corners=6pt, draw=#1!38, fill=#1!5, line width=0.55pt, inner xsep=7pt, inner ysep=11pt},
  bus/.style={line width=0.72pt, draw=#1!85!black},
  arrow/.style={-{Latex[length=2.4mm,width=1.7mm]}, line width=0.76pt, draw=heleoInk, shorten <=1pt, shorten >=1pt},
  bluearrow/.style={arrow, draw=heleoBlue!85!black},
  cyanarrow/.style={arrow, draw=heleoCyan!85!black},
  orangearrow/.style={arrow, draw=heleoOrange!90!black},
  greenarrow/.style={arrow, draw=heleoGreen!85!black},
  bluebus/.style={bus=heleoBlue},
  cyanbus/.style={bus=heleoCyan},
  orangebus/.style={bus=heleoOrange},
  greenbus/.style={bus=heleoGreen}
]

\node[inputcard] (s2) at (0,4.05) {\textbf{Sentinel-2 L1C}\\B02 reflectance\\view/solar angles};

\node[processcard] (cloudmask) at (4.10,4.05) {\textbf{Cloud mask}\\SEnSeIv2 mask\\thin + thick retained};
\node[processcard, above=0.65cm of cloudmask] (cloudindex) {\textbf{Cloud index}\\\mbox{B02 min/max} baseline\\normalized signal $n$};
\node[processcard, below=0.65cm of cloudmask] (cloudheight) {\textbf{Cloud height}\\Stereo retrieval\\effective height $h$};

\node[retrievalcard] (shadow) at (8.30,4.05) {\textbf{Shadow projection}\\solar/satellite geometry\\surface shadow index SI};
\node[retrievalcard] (clearness) at (12.50,5.65) {\textbf{Clearness mapping}\\Heliosat-2 $k_c(\mathrm{SI})$\\clear sky modulation};
\node[productcard, below=0.75cm of clearness] (product) {\textbf{HeLEOsat product}\\10 m GHI grid\\$k_c\,\mathrm{GHI}_{\mathrm{clear}}$};

\node[validcard] (matching) at (16.90,5.25) {\textbf{Ground matching}\\station pixels\\reference times};
\node[validcard, below=0.70cm of matching] (diagnostics) {\textbf{Validation}\\\textbf{diagnostics}\\metrics by regime\\\mbox{network + scale tests}\\spectra + Taylor};
\node[supportcard, draw=heleoGreen!82, fill=heleoGreen!8, below=0.70cm of diagnostics] (sirta) {\textbf{Reference data}\\\mbox{BSRN + PyrNet GHI}\\Cloudnet profiles};

\node[supportcard, text width=3.05cm, draw=heleoOrange!74, fill=heleoOrange!7] (cams) at (shadow.center |- sirta.center) {\textbf{CAMS}\\clear-sky GHI\\15 min field};

\begin{scope}[on background layer]
  \node[group=heleoBlue, fit=(s2)] (inputgroup) {};
  \node[group=heleoCyan, fit=(cloudindex)(cloudmask)(cloudheight)] (processgroup) {};
  \node[group=heleoOrange, fit=(shadow)(clearness)(product)(cams)] (retrievalgroup) {};
  \node[group=heleoGreen, fit=(matching)(diagnostics)(sirta)] (validationgroup) {};
\end{scope}

\node[stage=heleoBlue] at ($(inputgroup.north)+(0,0.18)$) {Input data};
\node[stage=heleoCyan] at ($(processgroup.north)+(0,0.18)$) {Sentinel-2 processing};
\node[stage=heleoOrange] at ($(retrievalgroup.north)+(0,0.18)$) {Irradiance retrieval};
\node[stage=heleoGreen] at ($(validationgroup.north)+(0,0.18)$) {Validation};

\node[badge, fill=heleoBlue] at ($(s2.west)+(-0.28,0)$) {S2};
\node[badge, fill=heleoSun!88!black] at ($(cams.west)+(-0.28,0)$) {CS};
\node[badge, fill=heleoGreen!82!black] at ($(sirta.west)+(-0.28,0)$) {REF};

\coordinate (s2split) at ($(s2.east)!0.5!(cloudmask.west)$);
\coordinate (s2top) at (s2split |- cloudindex.west);
\coordinate (s2mid) at (s2split |- cloudmask.west);
\coordinate (s2bot) at (s2split |- cloudheight.west);
\draw[bluebus] (s2.east) -- (s2split);
\draw[bluebus] (s2top) -- (s2bot);
\draw[bluearrow] (s2top) -- (cloudindex.west);
\draw[bluearrow] (s2mid) -- (cloudmask.west);
\draw[bluearrow] (s2bot) -- (cloudheight.west);

\coordinate (procMid) at ($(cloudmask.east)!0.5!(shadow.west)$);
\coordinate (procTop) at (procMid |- cloudindex.east);
\coordinate (procBot) at (procMid |- cloudheight.east);
\draw[cyanbus] (cloudindex.east) -- (procTop);
\draw[cyanbus] (cloudmask.east) -- (procMid);
\draw[cyanbus] (cloudheight.east) -- (procBot);
\draw[cyanbus] (procTop) -- (procBot);
\draw[cyanarrow] (procMid) -- (shadow.west);

\coordinate (retrievalLane) at ($(shadow.east)!0.5!(clearness.west)$);
\draw[orangearrow, rounded corners=3pt] (shadow.east) -- (shadow.east -| retrievalLane) |- (clearness.west);
\draw[orangearrow] (clearness.south) -- (product.north);
\draw[orangearrow, rounded corners=3pt] (cams.east) -| (product.south);

\coordinate (validationLane) at ($(product.east)!0.5!(matching.west)$);
\draw[greenarrow, rounded corners=3pt] (product.east) -- (product.east -| validationLane) |- (matching.west);
\draw[greenarrow] (matching.south) -- (diagnostics.north);
\draw[greenarrow] (sirta.north) -- (diagnostics.south);

\coordinate (legendbaseline) at ($(validationgroup.south)+(0,-0.55)$);
\node[font=\sffamily\linespread{1}\fontsize{8}{10}\selectfont, text=heleoInk, align=left, anchor=north west] at (inputgroup.west |- legendbaseline)
  {GHI = global horizontal irradiance; BSRN = Baseline Surface Radiation Network; SI = shadow index.};

\end{tikzpicture}%
}
\caption{HeLEOsat retrieval and validation workflow. The retrieval uses Sentinel-2 reflectance, stereo cloud-height estimates, cloud masking, solar-satellite geometry, and CAMS clear-sky GHI to produce \SI{10}{\metre} GHI maps. Validation uses SIRTA BSRN, C3SAR PyrNet, and Cloudnet observations.}
\label{fig:workflow}
\end{figure}

\begin{figure}[!htbp]
\centering
\includegraphics[width=\textwidth]{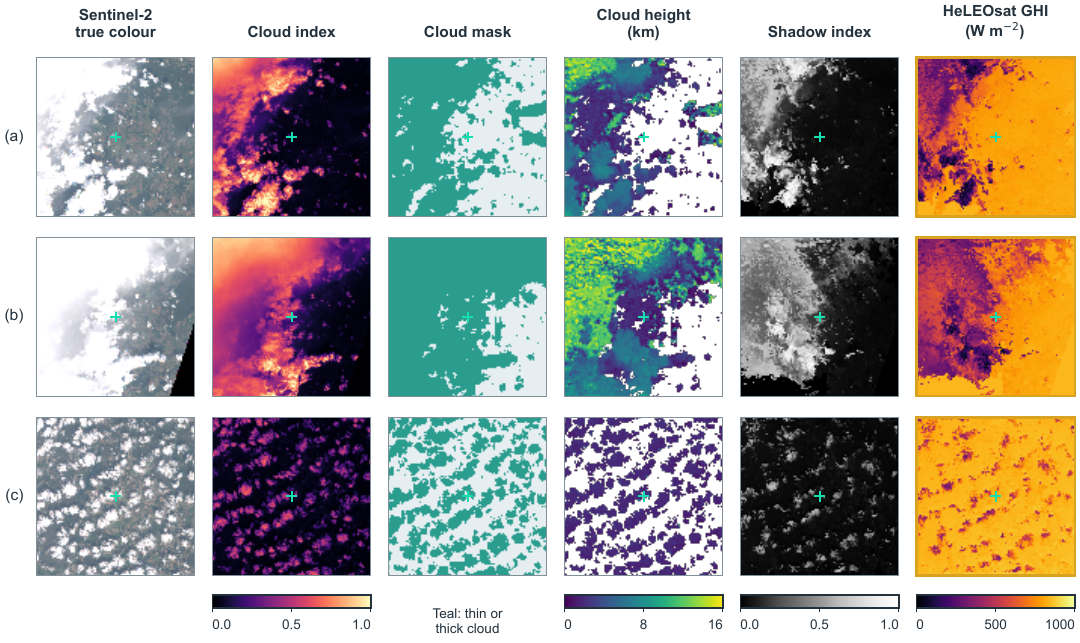}
\caption{HeLEOsat processing chain for three Sentinel-2 acquisitions over an approximately \SI{30}{\kilo\metre}-square area centred on Lindenberg. Columns show true colour, cloud index, cloud mask, cloud height, shadow index, and retrieved GHI on the same geographic extent. The mask has \SI{100}{\metre} cells. Cloud height is retained only within that mask. The green cross marks the station. Rows correspond to 21 June 2026 at 10:16:21 UTC, 21 June 2026 at 10:26:36 UTC, and 8 June 2026 at 10:16:38 UTC. The GHI output column is highlighted. Contains modified Copernicus Sentinel data and CAMS clear-sky radiation data.}
\label{fig:lindenberg-pipeline}
\end{figure}

HeLEOsat combines a reflectance-derived cloud index, cloud-height information, solar--satellite geometry, and clear-sky GHI. Figure~\ref{fig:workflow} summarizes the retrieval and validation workflow, and Appendix~\ref{app:implementation} gives the numerical settings. Figure~\ref{fig:lindenberg-pipeline} follows the pixelwise processing chain, from L1C reflectance to irradiance levels, for three Lindenberg acquisitions. The scene dates and times are taken from the tile acquisition metadata.

\subsection{Reflectance baseline and cloud index}
\label{sec:cloud-index}

For each location \((x,y)\) and acquisition time \(t\), Sentinel-2 Band 2 top-of-atmosphere reflectance \(\rho(x,y,t)\) is normalized using a local lower envelope and an archive-wide bright reference. Reflectance conversion uses the additive offset and quantification factor in the product metadata \citep{S2Processing}, dividing digital numbers by \num{10000} alone does not yield physical reflectance for products with an additive offset. A common additive offset cancels in the normalized index when applied consistently to the scene and both reference values (Appendix~\ref{app:implementation}). The lower envelope \(\rho_{\min}(x,y)\) is the minimum across acquisitions at that location. The scalar upper reference \(\rho_{\max}\) is the spatial 90th percentile of the map of temporal maxima. The cloud index is
\begin{equation}
 n(x,y,t)=\frac{\rho(x,y,t)-\rho_{\min}(x,y)}{\rho_{\max}-\rho_{\min}(x,y)} .
\label{eq:cloud-index}
\end{equation}
The index is clipped to \([0,1]\), and invalid reference values are excluded. This normalization follows the Heliosat principle of separating surface brightness from cloud reflectance \citep{Rigollier2004, Beyer1996}. It is a radiometric proxy, not a direct measurement of cloud optical depth or transmittance.

\subsection{Cloud height and cloud masking}
\label{sec:cloud-height}

The auxiliary height input is obtained from multi-band Sentinel-2 stereo matching, using the short acquisition-time differences between spectral bands. As the satellite moves along track, an elevated cloud appears displaced relative to the surface. From this displacement can be derived the cloud top height. This stereo approach was used as a reference target for a machine-learning emulator developped by \citet{BornePons2026}. The archived inputs evaluated here are generated by direct candidate-height correlation. For along-track offset \(\Delta x\), pixel size \(p\), band-acquisition time difference \(\Delta t_{\mathrm{band}}\), satellite altitude \(H_{\mathrm{sat}}\), and orbital velocity \(V_{\mathrm{orb}}\), the stereo height scale is approximated by
\begin{equation}
 h = \frac{H_{\mathrm{sat}}}{V_{\mathrm{orb}}}\,\frac{\Delta x\,\,p}{\Delta t_{\mathrm{band}}} .
\label{eq:parallax-height}
\end{equation}
Candidate heights are converted to inter-band offsets and ranked by image correlation. Related Sentinel-2 stereo principles are described by \citet{Krauss2021}. We assess the height field estimation against Cloudnet CTH and use it as an auxiliary geometric input for the HeLEOsat method. Cloud top is not necessarily the effective radiative height of an optically thick or multi-layer cloud.

The height samples are interpolated to the satellite grid masking out pixels that are not classified as cloud by the segmentation model SEnSeIv2 \citep{Francis2024}. Other pixels are assigned a height of zero. This avoids interpreting spurious clear-surface height predictions as clouds. The numerical interpolation and displacement-grid settings are given in Appendix~\ref{app:implementation}. A \SI{10}{\metre} output grid should not be interpreted as an independently resolved cloud-height measurement every \SI{10}{\metre}.

\subsection{Shadow index}
\label{sec:shadow-index}

\begin{figure}[!htbp]
\centering
\begin{tikzpicture}[x=0.94cm,y=0.85cm,font=\sffamily\small,
  ray/.style={line width=1.1pt,-{Latex[length=2.2mm]}},
  guide/.style={densely dashed,draw=heleoLine,line width=0.7pt}]
\fill[heleoPaper] (-0.1,-0.06) rectangle (12,-0.4);
\draw[heleoInk,line width=0.8pt] (-0.1,0)--(12,0);
\node[anchor=east,text=heleoInk] at (12,-0.65) {Surface};
\draw[guide] (5,0)--(5,5.25);
\draw[guide] (5.7,3)--(10.6,3);
\draw[heleoBlue,line width=1pt] (1.7,-0.3)--(7.3,5.3);
\draw[ray,heleoBlue] (7.3,5.3)--(5.45,3.45);
\draw[ray,heleoOrange] (2.7,5.3)--(4.55,3.45);
\draw[ray,heleoOrange] (5.35,2.65)--(8,0);
\filldraw[fill=heleoBlue!12,draw=heleoBlue,line width=0.9pt]
  (5,3) ellipse (0.64 and 0.27);
\node[anchor=west,text=heleoInk,fill=white,inner sep=3pt] at (5.85,3) {Cloud};
\node[text=heleoOrange,anchor=south east] at (2.65,5.4) {Sun};
\node[text=heleoBlue,anchor=south west,align=left] at (7.35,5.4) {LEO sensor};
\draw[heleoOrange] (5,4.15) arc[start angle=90,end angle=135,radius=1.15];
\draw[heleoBlue] (5.74,3.74) arc[start angle=45,end angle=90,radius=1.05];
\node[text=heleoOrange] at (4.22,4.6) {$\theta_{\mathrm{sun}}$};
\node[text=heleoBlue] at (5.8,4.5) {$\theta_{\mathrm{sat}}$};
\draw[{Latex[length=1.8mm]}-{Latex[length=1.8mm]},heleoInk] (10.45,0.05)--(10.45,2.95);
\node[anchor=west] at (10.6,1.5) {Height $h$};
\fill[heleoBlue] (2,0) circle(2pt);
\fill[heleoInk] (5,0) circle(2pt);
\draw[heleoOrange,line width=3pt] (7.4,0)--(8.6,0);
\node[align=center,anchor=north,text=heleoBlue] at (2,-0.25) {Apparent cloud\\position in image};
\node[align=center,anchor=north] at (5,-0.25) {Position below\\the cloud};
\node[align=center,anchor=north,text=heleoOrange] at (8,-0.25) {Surface\\shadow};
\draw[{Latex[length=1.8mm]}-{Latex[length=1.8mm]},heleoInk] (2,-2.0)--(8,-2.0);
\node[fill=white,inner sep=3pt] at (5,-2.0) {Parallax + solar displacement};
\end{tikzpicture}
\caption{Geometry of the retrieval in a vertical cross-section, with the solar and viewing directions shown in the same plane for illustration. The satellite image places an elevated cloud at an apparent surface position along the line of sight. Correcting this parallax and following the incident sunlight locates the surface shadow. The full calculation also uses both azimuth angles\rev{, while} the height and zenith angles control the displacement magnitude. A pyranometer samples irradiance at a fixed surface location, not at the apparent cloud position in the image.}
\label{fig:geometry}
\end{figure}
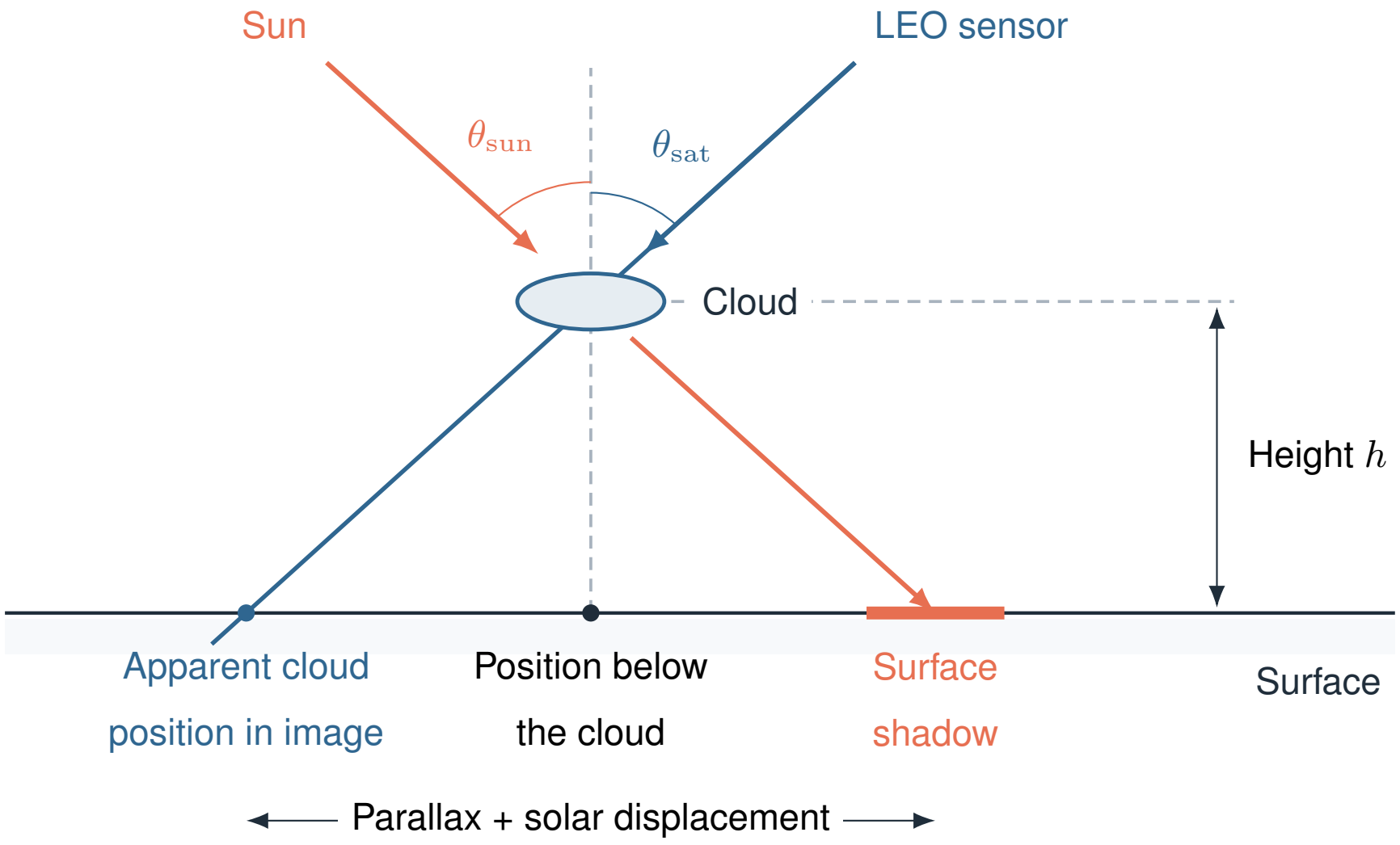

Figure~\ref{fig:geometry} illustrates the geometric problem: the apparent cloud location in the satellite image differs from both the point directly below the cloud and its surface shadow. The cloud-height field is combined with solar and satellite geometry to project cloud effects to the ground. Let \(\theta_{\mathrm{sun}}\) and \(\phi_{\mathrm{sun}}\) be the solar zenith and azimuth angles, and let \(\theta_{\mathrm{sat}}\) and \(\phi_{\mathrm{sat}}\) be the satellite zenith and azimuth angles. For cloud height \(h\) and pixel size \(p\), the horizontal displacement from the observed cloud location to the cloud shadow location in pixel units is :
\begin{align}
 \Delta x &= \frac{h}{p}\left(\tan \theta_{\mathrm{sat}}\sin \phi_{\mathrm{sat}} - \tan \theta_{\mathrm{sun}}\sin \phi_{\mathrm{sun}}\right), \\
 \Delta y &= \frac{h}{p}\left(\tan \theta_{\mathrm{sat}}\cos \phi_{\mathrm{sat}} - \tan \theta_{\mathrm{sun}}\cos \phi_{\mathrm{sun}}\right).
\label{eq:shadow-displacement}
\end{align}
Here \(x\) and \(y\) increase eastward and northward. As a result, the raster-row displacement has the opposite sign to \(\Delta y\). The resulting cloud-index projection defines the shadow index (SI). The evaluated implementation approximates this operation by inverse resampling on a coarser displacement grid and interpolation back to the \SI{10}{\metre} output grid (Appendix~\ref{app:implementation}). Each ground pixel therefore takes its value from a single source location. Consequently, the attenuation of several clouds overlapping is not combined in the corresponding shadow. In addition, missing source pixels at image edges can introduce artefacts.

The nonnegative SI is a geometric cloud-brightness proxy. Differences between source-cloud and destination-shadow masks are important in inverse resampling, particularly at cloud edges. The Palaiseau products additionally set SI to zero wherever the undisplaced height mask is zero, i.e. no cloud. In contrast, the Lindenberg products do not apply that final mask. This numerical difference is retained explicitly when interpreting the two validation datasets and is discussed in Section~\ref{sec:discussion}.

\subsection{Clearness-index mapping and GHI}
\label{sec:ghi-inversion}

The shadow index is mapped to a clearness index using the Heliosat-2 piecewise relation \citep{Rigollier2004}:
\begin{equation}
 k_c(\mathrm{SI}) =
\begin{cases}
1.20, & \mathrm{SI} < -0.2,\\
1-\mathrm{SI}, & -0.2 \leq \mathrm{SI} < 0.8,\\
2.0667 - 3.6667\,\mathrm{SI} + 1.6667\,\mathrm{SI}^2, & 0.8 \leq \mathrm{SI} < 1.1,\\
0.05, & \mathrm{SI} \geq 1.1.
\end{cases}
\label{eq:kc}
\end{equation}
The GHI field is then
\begin{equation}
 \mathrm{GHI}(x,y,t)=k_c(x,y,t)\,\mathrm{GHI}_{\mathrm{clear}}(x,y,t),
\label{eq:ghi}
\end{equation}
where \(\mathrm{GHI}_{\mathrm{clear}}\) is the selected CAMS clear-sky field on the satellite grid. The SI used here is nonnegative, so the negative-index enhancement branch of Eq.~(\ref{eq:kc}) is unreachable and GHI cannot exceed its own clear-sky baseline. For the Lindenberg implementation, clipping the cloud index to \([0,1]\) and using linear shadow resampling also restrict SI to \([0,1]\). The minimum reachable factor is therefore \(k_c(1)=0.0667\), approximately \SI{6.7}{\percent} of clear-sky GHI. The \(k_c=0.05\) branch requires SI\(\geq1.1\) and is not reached by these inputs. This empirical mapping applies to GHI, \(k_c\) is not a separately retrieved direct-beam transmittance.

The final column in Figure~\ref{fig:lindenberg-pipeline} shows the irradiance output. Its cloud-scale spatial structure comes from the Sentinel-2 index and geometric resampling. The clear-sky field supplies the slowly varying baseline.

\section{Validation methodology}
\label{sec:validation}

\subsection{Ground matching and averaging scales}
\label{sec:matching}
\label{sec:multiscale}

Each station used for validating the HeLEOsat method is located in the satellite grid using its geographic coordinates. The native-pixel comparison uses the exact pixel location of the station. Area averages use centred square windows around it. Only the sampled station locations are compared with ground measurements, not every image pixel. All reference times are in UTC and are taken from the Sentinel-2 tile metadata. The tile time is the mean acquisition time of the valid pixels in the scene, not the exact acquisition time of the pixels over each station \citep{S2PSD}. Appendix~\ref{app:implementation} gives the reproducible metadata and coordinate conventions.

At the Palaiseau observatory, the primary GHI comparison averages a \(5\times5\)-pixel satellite window, equivalent to \(\SI{50}{\metre}\times\SI{50}{\metre}\), and the centred 10-minute BSRN interval (\(\pm\SI{5}{\minute}\)). This small area average reduces sensitivity to pixel placement but does not change the output grid spacing. Because a stationary pyranometer and a satellite image do not sample the same evolving cloud field, we also test square satellite footprints with side lengths \SIlist{10;30;50;110;210;510}{\metre} and centred BSRN intervals of \SIlist{1;5;10;15;30;60}{\minute}. These are matching-scale sensitivities, not alternative retrieval resolutions.

The cloud-height comparison uses the arithmetic mean of positive satellite heights in a \(401\times401\)-pixel (\SI{4.01}{\kilo\metre}-square) window and valid Cloudnet CTH averaged over the centred 10-minute interval. At Palaiseau, height statistics include only acquisitions classified as overcast, broken cloud, or multi-layer cloud, with valid heights in both datasets. Clear-classified acquisitions are excluded from this height comparison but remain eligible for GHI validation. A wider window is used because the height field is much noisier locally than GHI. This is a fixed diagnostic scale, not a uniquely optimal scale for every cloud regime. Appendix~\ref{app:height} reports the dependence on window size. The stereo heights are derived from inter-band parallax in the orthorectified Level-1C product, in which the terrain surface has no inter-band offset, so they are heights above ground. 


\subsection{Distributed PyrNet comparison}
\label{sec:pyrnet-method}

For each PyrNet station and overpass, the native \SI{10}{\metre} HeLEOsat pixel is paired with the nearest quality-controlled \SI{1}{\hertz} observation to the tile acquisition time. No additional satellite-area or ground-time averaging is applied. The largest actual sample-time difference is \SI{0.494}{\second}. This describes ground-sample selection, not subsecond knowledge of the satellite exposure time at every station. Bias, RMSE, and Pearson correlation are computed separately for each scene. Statistics pooled across all station pairs are reported separately because they also reflect irradiance variation between overpasses. PyrNet averaging durations of 5, 20, and 120 s are tested only to quantify sensitivity to reference smoothing.

\subsection{Cloud regime and validation metrics}
\label{sec:regimes}
\label{sec:metrics}

The sky regimes at SIRTA are assigned using Cloudnet profiles within \(\pm\SI{10}{\minute}\) of the overpass. A cloud fraction below 0.1 defines clear conditions. Overcast conditions require cloud fraction above 0.9, a single layer, and cloud-base-height standard deviation below \SI{200}{\metre}. A central profile with at least two separated cloud layers is classified as multi-layer, and the remaining cloudy cases are classified as broken cloud. Height classes are based on the central cloud base: low below \SI{2}{\kilo\metre}, middle between \SI{2}{\kilo\metre} and \SI{6}{\kilo\metre}, and high above \SI{6}{\kilo\metre}. A clear regime can coexist with a few valid cloud-top observations in the averaging interval because the clear threshold permits cloud fraction up to 0.1. Regime labels are not inferred from the GHI correlation.

For measured GHI \(m_i\) and satellite-retrieved GHI \(s_i\), \(i=1,\ldots,n\), we calculate mean bias error (MBE), mean absolute error (MAE), root-mean-square error (RMSE), and Pearson correlation \(r\):
\begin{align}
 \mathrm{MBE}&=n^{-1}\sum_i(s_i-m_i), &
 \mathrm{MAE}&=n^{-1}\sum_i|s_i-m_i|,\\
 \mathrm{RMSE}&=\sqrt{n^{-1}\sum_i(s_i-m_i)^2}, &
 r&=\frac{\sum_i(m_i-\bar m)(s_i-\bar s)}{\sqrt{\sum_i(m_i-\bar m)^2\sum_i(s_i-\bar s)^2}}.
 \label{eq:metrics}
\end{align}
Relative MBE and RMSE are \(100\times\mathrm{MBE}/\bar m\) and \(100\times\mathrm{RMSE}/\bar m\), expressed in percent. Each subset uses its own mean measured GHI, and overall metrics are recomputed from all pairs, not obtained by averaging regime percentages. Where {\(r^2\)} is reported, it is the squared Pearson correlation, which does not replace an error measure. Pooled network RMSE is \(\sqrt{\sum_j n_j\mathrm{RMSE}_j^2/\sum_j n_j}\), where \(n_j\) is the valid station count in scene \(j\).

\subsection{Simultaneous two-station cloud-height test}
\label{sec:two-station-method}

The Lindenberg--Falkenberg test uses the same \SI{4.01}{\kilo\metre}-square window at each station without tuning the scale on these data. The windows do not overlap. Positive satellite heights are averaged separately around each station and compared with the nearest reliable Cloudnet cloud top above ground level, accepting a maximum time difference of \SI{20}{\second}. This tests absolute agreement at two distinct locations within the same scene.

For acquisitions with a valid comparison at both stations, we also calculate
\begin{equation}
 \Delta h=h_{\mathrm{LIN}}-h_{\mathrm{FAL}}
 \label{eq:two-station-delta}
\end{equation}
for the satellite and Cloudnet separately. Positive contrast means higher cloud tops at Lindenberg, and negative contrast means higher cloud tops at Falkenberg. Agreement requires both the sign and magnitude of these two differences to match. A scene-wide additive height bias cancels in this test, making it more informative about local spatial structure than the pooled absolute-height correlation. Acquisition-level resampling preserves the pairing between stations, and a scene-permutation test evaluates contrast correlation. Additional window sizes and a centred 20-minute Cloudnet average are sensitivity checks.

\subsection{Spatial and temporal variability diagnostics}
\label{sec:spectral}
\label{sec:taylor-reconstruction}

Two supplementary analyses test whether the satellite field contains spatial variability consistent with a ground time series. Under the Taylor frozen-advection hypothesis, a cloud pattern moves without evolving, so spatial frequency \(k\) maps to temporal frequency \(f=k|v_c|\), where \(|v_c|\) is the cloud advection speed \citep{Taylor1938}. Power spectral density (PSD) measures how variance is distributed across spatial or temporal frequencies. We compare satellite and BSRN PSDs only for paired acquisitions, using Cloudnet model winds and a frequency interval resolved by both datasets. The spectral convention, taper, sampling restrictions, and results are given in Appendix~\ref{app:spectra}.

A related diagnostic constructs a synthetic time series by sampling a path through the satellite map that passes the station at the overpass time. Eight broken-cloud cases with the largest centred 10-minute BSRN variability are examined, first using Cloudnet wind and then choosing a path that maximizes correlation with the same observed time series. This second calculation is explicitly an in-sample alignment diagnostic, not independent validation or a forecast. Appendix~\ref{app:taylor} gives the path equation, search constraints, and individual cases.

\section{Results}
\label{sec:results}

We first present the GHI evaluation, which is the main output of HeLEOsat, at SIRTA (Sects.~\ref{sec:ghi-results} and~\ref{sec:scale-results}) and against PyrNet (Sect.~\ref{sec:pyrnet-results}). The cloud-height validation follows (Sects.~\ref{sec:cloud-results} and~\ref{sec:two-station-results}) because cloud heights are an auxiliary input whose errors help explain the GHI results.

\subsection{GHI at the Palaiseau BSRN station}
\label{sec:ghi-results}

\begin{figure}[!htbp]
\centering
\includegraphics[width=\textwidth]{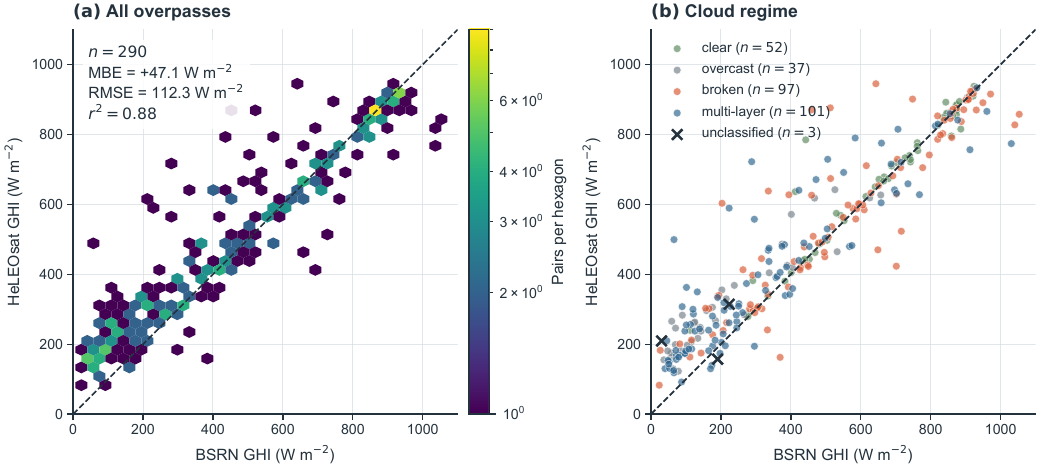}
\caption{HeLEOsat and BSRN GHI at Palaiseau for the \SI{50}{\metre}-square/10-minute comparison. (a) Pair density for all 290 overpasses. (b) Cloudnet regime, including the three unclassified pairs. Dashed lines indicate equality with measured GHI, not a clear-sky limit.}
\label{fig:ghi-density}
\end{figure}

The \SI{50}{\metre}-square satellite and centred 10-minute BSRN comparison contains 290 overpasses. It gives MBE \SI{47.1}{\watt\per\metre\squared}, MAE \SI{75.8}{\watt\per\metre\squared}, RMSE \SI{112.3}{\watt\per\metre\squared}, and Pearson \(r=0.94\). Relative RMSE is \SI{25.0}{\percent}, normalized by the mean measured GHI of \SI{448.7}{\watt\per\metre\squared}. Table~\ref{tab:headline-results} reports the regime breakdown, and Figure~\ref{fig:ghi-density} shows all pairs. For the same 290 pairs and averaging interval, CAMS all-sky GHI gives MBE \mbox{\SI{0.8}{\watt\per\metre\squared}}, MAE \mbox{\SI{62.4}{\watt\per\metre\squared}}, RMSE \mbox{\SI{106.0}{\watt\per\metre\squared}} (\mbox{\SI{23.6}{\percent}}), and {\(r=0.93\)}. Paired bootstrap resampling of the overpasses (Table~\ref{tab:headline-results}) shows that HeLEOsat has the larger bias magnitude, with a 95\,\% interval of \mbox{\SI{27}{\watt\per\metre\squared}} to \mbox{\SI{54}{\watt\per\metre\squared}} for the difference. The RMSE and correlation of the two products do not differ significantly. The 95\,\% intervals for the HeLEOsat-minus-CAMS difference are \mbox{\SI{-13}{\watt\per\metre\squared}} to \mbox{\SI{26}{\watt\per\metre\squared}} in RMSE and $-$0.02 to 0.03 in \(r\). There are 287 classified pairs and three without a Cloudnet regime label. All 290 are included in the overall statistics.

\begin{table}[!htbp]
\centering
\caption{Palaiseau GHI validation of HeLEOsat and CAMS all-sky GHI for the same pairs, using a \mbox{\SI{50}{\metre}}-square satellite footprint and a centred 10-minute BSRN interval. Error magnitudes are in \mbox{\si{\watt\per\metre\squared}}, relative errors (rMBE and rRMSE) are percentages of the mean measured GHI for each row, and \(r\) is the Pearson correlation coefficient. Uncertainties are one standard error from \mbox{10\,000} bootstrap resamples of the overpasses in each row, keeping the two products paired. A value is in bold when it is the better of the two and the 95\,\% bootstrap interval of the paired difference excludes zero. Both values are in bold when neither product is significantly better, judged by the magnitude for MBE and rMBE. The unclassified row makes the total sample count explicit. It contains only three pairs, so its correlation, uncertainties, and significance are not assessed.}
\label{tab:headline-results}
\footnotesize
\setlength{\tabcolsep}{4pt}
\begin{tabular}{lrlrrrrrr}
\toprule
Regime & \(n\) & Product & MBE & MAE & RMSE & rMBE & rRMSE & \(r\)\\
\midrule
Clear & 52 & HeLEOsat & \textbf{17.3} $\pm$ 8.5 & \textbf{27.3} $\pm$ 7.9 & \textbf{63.6} $\pm$ 19.6 & \textbf{2.7} $\pm$ 1.4 & \textbf{9.8} $\pm$ 3.1 & \textbf{0.96} $\pm$ 0.03\\
 & & CAMS & \textbf{3.0} $\pm$ 7.3 & \textbf{27.2} $\pm$ 6.2 & \textbf{52.6} $\pm$ 11.4 & \textbf{0.5} $\pm$ 1.1 & \textbf{8.1} $\pm$ 1.9 & \textbf{0.97} $\pm$ 0.01\\
\addlinespace
Overcast & 37 & HeLEOsat & 96.1 $\pm$ 9.9 & 101.8 $\pm$ 8.3 & 113.6 $\pm$ 7.4 & 40.8 $\pm$ 9.4 & 48.2 $\pm$ 9.0 & \textbf{0.96} $\pm$ 0.02\\
 & & CAMS & \textbf{22.2} $\pm$ 11.5 & \textbf{46.1} $\pm$ 9.4 & \textbf{73.7} $\pm$ 15.6 & \textbf{9.4} $\pm$ 5.1 & \textbf{31.3} $\pm$ 7.9 & \textbf{0.95} $\pm$ 0.02\\
\addlinespace
Broken & 97 & HeLEOsat & \textbf{23.9} $\pm$ 11.5 & \textbf{71.1} $\pm$ 9.3 & \textbf{116.3} $\pm$ 13.5 & \textbf{4.3} $\pm$ 2.2 & \textbf{21.0} $\pm$ 2.8 & \textbf{0.91} $\pm$ 0.02\\
 & & CAMS & \textbf{$-$12.5} $\pm$ 11.5 & \textbf{69.0} $\pm$ 9.4 & \textbf{115.1} $\pm$ 14.2 & \textbf{$-$2.2} $\pm$ 2.0 & \textbf{20.8} $\pm$ 2.6 & \textbf{0.91} $\pm$ 0.03\\
\addlinespace
Multi-layer & 101 & HeLEOsat & 65.8 $\pm$ 10.6 & \textbf{95.1} $\pm$ 8.2 & \textbf{126.5} $\pm$ 12.0 & 20.0 $\pm$ 4.2 & \textbf{38.4} $\pm$ 4.9 & \textbf{0.90} $\pm$ 0.02\\
 & & CAMS & \textbf{4.3} $\pm$ 12.6 & \textbf{81.3} $\pm$ 9.6 & \textbf{126.9} $\pm$ 17.1 & \textbf{1.3} $\pm$ 3.9 & \textbf{38.5} $\pm$ 5.6 & \textbf{0.87} $\pm$ 0.04\\
\addlinespace
Unclassified & 3 & HeLEOsat & \textbf{78.9} & \textbf{101.2} & \textbf{117.6} & \textbf{53.3} & \textbf{79.4} & --\\
 & & CAMS & \textbf{11.8} & \textbf{19.8} & \textbf{27.5} & \textbf{8.0} & \textbf{18.5} & --\\
\midrule
All & 290 & HeLEOsat & 47.1 $\pm$ 6.0 & 75.8 $\pm$ 4.9 & \textbf{112.3} $\pm$ 7.1 & 10.5 $\pm$ 1.6 & \textbf{25.0} $\pm$ 2.0 & \textbf{0.94} $\pm$ 0.01\\
 & & CAMS & \textbf{0.8} $\pm$ 6.1 & \textbf{62.4} $\pm$ 5.0 & \textbf{106.0} $\pm$ 9.1 & \textbf{0.2} $\pm$ 1.4 & \textbf{23.6} $\pm$ 2.1 & \textbf{0.93} $\pm$ 0.01\\
\bottomrule
\end{tabular}
\end{table}

For HeLEOsat, all four regimes have a positive mean bias, with the smallest relative bias under clear conditions and the largest under overcast conditions. The high correlation (\(r=0.96\)) under overcast conditions indicates that the retrieval follows changes in measured irradiance, even though its estimates are systematically too high on average. Residuals of clear-sky regimes can include differences between CAMS clear-sky GHI and the station measurement, finite-interval sampling, and clouds present in part of the averaging window. The comparison alone does not separate these contributions. Residual distributions are provided in Appendix~\ref{app:height}. Overall, CAMS has smaller errors under clear and overcast skies. The difference is significant only under overcast cloud, where the RMSE is \mbox{\SI{73.7}{\watt\per\metre\squared}} for CAMS and \mbox{\SI{113.6}{\watt\per\metre\squared}} for HeLEOsat, with a 95\,\% interval of \mbox{\SI{6}{\watt\per\metre\squared}} to \mbox{\SI{73}{\watt\per\metre\squared}} for the difference. Under broken and multi-layer cloud conditions, the RMSE differs by less than \mbox{\SI{1.5}{\watt\per\metre\squared}}. The correlations of the two products agree within their uncertainties in every regime, at 0.91 for both under broken clouds and 0.90 against 0.87 under multi-layer clouds. The overall difference between the products thus comes mainly from the HeLEOsat bias under thick cloud rather than from larger scatter.

\subsection{Effect of spatial and temporal averaging}
\label{sec:scale-results}

\begin{figure}[!htbp]
\centering
\includegraphics[width=\textwidth]{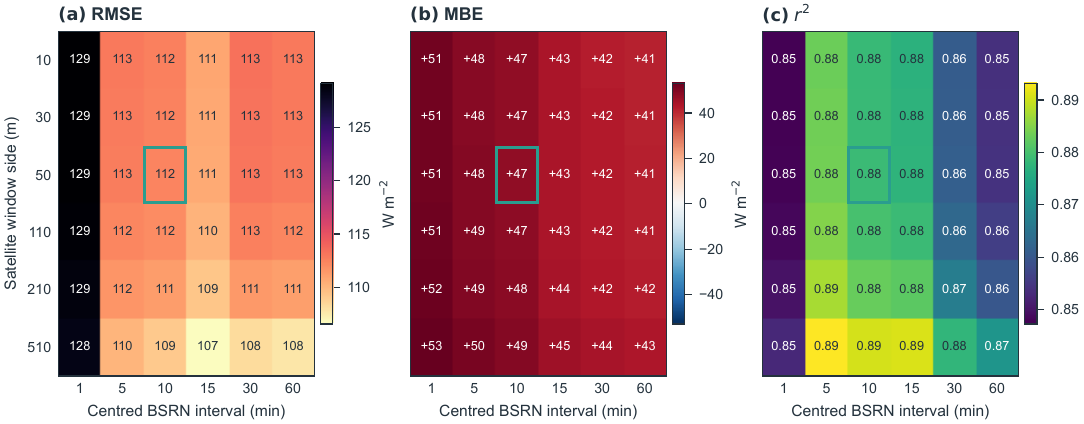}
\caption{Palaiseau GHI matching-scale sensitivity: (a) RMSE, (b) MBE, and (c) squared Pearson correlation. Rows show square satellite footprint side lengths in metres, and columns show the full duration of the centred BSRN averaging interval. The outlined cell denotes the primary \SI{50}{\metre}/10-minute comparison.}
\label{fig:scale-grid}
\end{figure}

At a fixed centred 1-minute BSRN interval, increasing the square satellite footprint side length from 10 to \SI{510}{\metre} reduces RMSE by only \SI{0.7}{\percent}, from 129.12 to \SI{128.20}{\watt\per\metre\squared}. At the native satellite pixel, extending the BSRN interval from 1 to 60 minutes reduces RMSE to \SI{112.88}{\watt\per\metre\squared} (\SI{12.6}{\percent}), although the lowest tested value occurs at 15 minutes, not 60 minutes. Reference-time averaging therefore affects the comparison more than satellite-area averaging over the tested scales (Figure~\ref{fig:scale-grid}). It changes the measured target and should not be interpreted as an improvement in retrieval resolution.

\subsection{Spatial GHI agreement with PyrNet}
\label{sec:pyrnet-results}

The 47 Sentinel-2 overpasses provide 2082 valid station pairs, with 43--45 stations per scene. Without additional averaging, pooled MBE is \SI{8.4}{\watt\per\metre\squared}, MAE is \SI{132.7}{\watt\per\metre\squared}, and RMSE is \SI{191.4}{\watt\per\metre\squared}. Relative RMSE is \SI{29.8}{\percent} of the mean measured GHI (\SI{641.9}{\watt\per\metre\squared}). Pooled Pearson correlation is 0.81, but the median within-scene correlation is only 0.36. The median scene RMSE is \SI{151.7}{\watt\per\metre\squared}. CAMS all-sky GHI at the station coordinates, taken from the 1-minute interval containing each overpass, gives pooled MBE \mbox{\SI{-90.6}{\watt\per\metre\squared}}, RMSE \mbox{\SI{259.2}{\watt\per\metre\squared}} (\mbox{\SI{40.4}{\percent}}), and Pearson correlation 0.68 for the same 2082 pairs, compared with \mbox{\SI{8.4}{\watt\per\metre\squared}}, \mbox{\SI{191.4}{\watt\per\metre\squared}}, and 0.81 for HeLEOsat. Its median scene RMSE is \mbox{\SI{206.2}{\watt\per\metre\squared}}, and its median within-scene correlation is 0.08. CAMS reproduces the network mean in clear scenes but underestimates many broken-cloud scenes. Its median within-scene standard deviation is \mbox{\SI{27}{\watt\per\metre\squared}}, compared with \mbox{\SI{43}{\watt\per\metre\squared}} for HeLEOsat and \mbox{\SI{157}{\watt\per\metre\squared}} for PyrNet. Positive bias in 22 scenes and negative bias in 25 scenes largely compensate, so the small pooled bias is not evidence of accurate individual maps.

\begin{figure}[!htbp]
\centering
\includegraphics[width=0.80\textwidth]{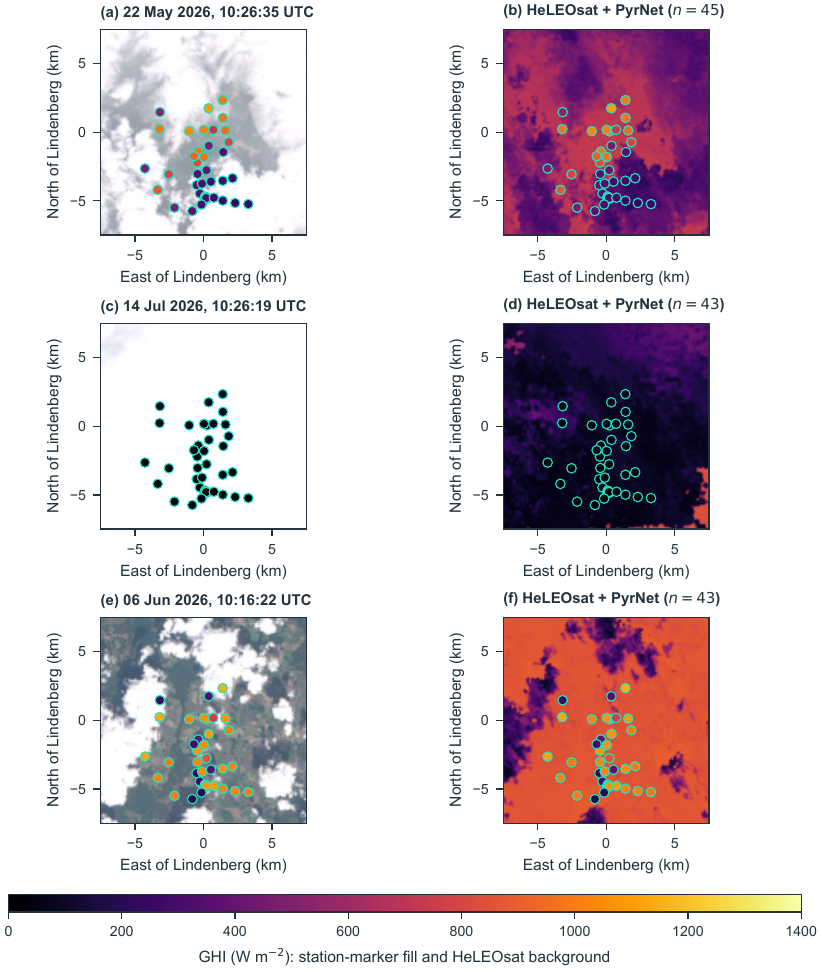}
\caption{Sentinel-2 true-colour imagery (left) and HeLEOsat GHI (right) over the PyrNet network for three acquisitions. Every circle is a station, coloured by its nearest quality-controlled GHI observation at the tile acquisition time. Marker fills and GHI maps share one colour scale. The \SI{15}{\kilo\metre}-square views are north-up, and dates and times are in UTC. RGB contrast is stretched for display. The map display is subsampled, but all validation pairs use native \SI{10}{\metre} station pixels. Contains modified Copernicus Sentinel data and CAMS radiation data.}
\label{fig:pyrnet-scenes}
\end{figure}

\begin{figure}[!htbp]
\centering
\includegraphics[width=\textwidth]{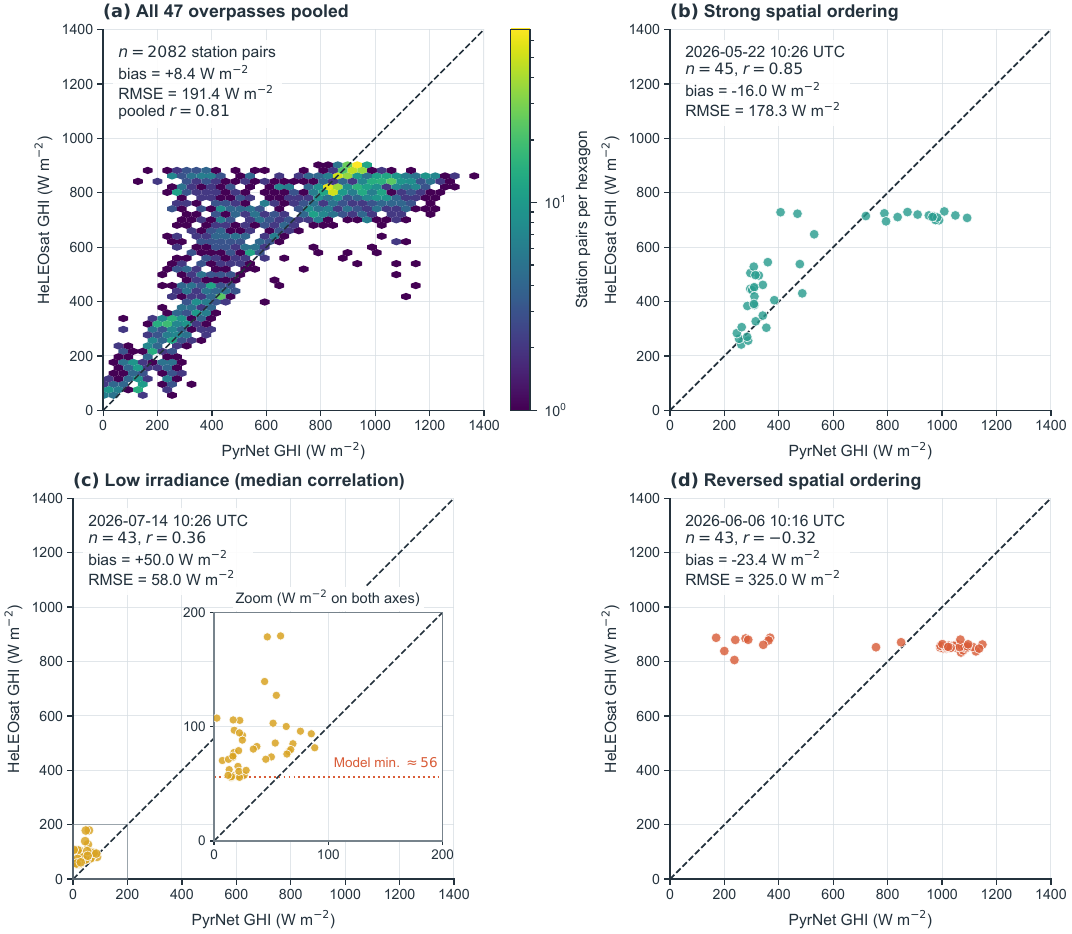}
\caption{HeLEOsat--PyrNet comparison at the native \SI{10}{\metre} station pixel and nearest \SI{1}{\hertz} ground sample. (a) All 2082 station pairs from 47 overpasses. (b) Strong and (d) reversed spatial ordering. (c) The lowest-irradiance scene, selected because its correlation is the median across all scenes. The inset enlarges the same 43 pairs to 0--\SI{200}{\watt\per\metre\squared} on both axes, and its dotted horizontal line marks the effective model minimum of approximately \SI{56}{\watt\per\metre\squared} for this scene. Dashed diagonals indicate one-to-one agreement. Acquisition times are in UTC.}
\label{fig:pyrnet-pairs}
\end{figure}

Figure~\ref{fig:pyrnet-scenes} places the network observations in their satellite scene context. Figure~\ref{fig:pyrnet-pairs} separates the pooled comparison from the same three individual acquisitions. Across all 47 scenes, 12 reach \(r\geq0.5\), five reach \(r\geq0.7\), and 12 have negative correlation. The positive and negative examples have the largest and smallest correlations among scenes with measured spatial GHI standard deviation of at least \SI{100}{\watt\per\metre\squared}. The middle example has the median correlation across all scenes, without that variability threshold. This selection does not identify a typical irradiance level or assign cloud regimes. A nearly uniform field can have low RMSE and low correlation simply because its spatial variance is small. Scene-level statistics and the temporal-averaging sensitivity are shown in Appendix~\ref{app:network}.

The low-irradiance acquisition on 14 July 2026 in Figure~\ref{fig:pyrnet-pairs}c has the lowest network-mean GHI of the 47 scenes. PyrNet averages \SI{35.0}{\watt\per\metre\squared}, compared with \SI{85.0}{\watt\per\metre\squared} from HeLEOsat. The \SI{50.0}{\watt\per\metre\squared} positive bias is \SI{143}{\percent} of the measured mean, despite an absolute RMSE of only \SI{58.0}{\watt\per\metre\squared}. Estimates exceed observations at 42 of 43 stations. The minimum reachable clearness factor gives a local output bound of approximately \SI{56}{\watt\per\metre\squared}, and 34 stations measure less than this bound. The mapping therefore cannot reproduce the low-irradiance observations, although this constraint alone does not explain every station error. The inset shows the same unsmoothed pairs on expanded axes.

The instantaneous PyrNet samples reach \SI{1364}{\watt\per\metre\squared}, whereas the paired HeLEOsat values reach \SI{902}{\watt\per\metre\squared}. In the Palaiseau comparison, the corresponding maxima are \SI{1053}{\watt\per\metre\squared} for the 10-minute BSRN mean and \SI{945}{\watt\per\metre\squared} for HeLEOsat. The plot ranges reflect these datasets, not different instrumental sensitivity limits. Temporal averaging suppresses short-lived shadow and enhancement extremes, and the comparisons also differ in location, year, and season. The spatially local clearness mapping cannot reproduce the full shadow-to-enhancement range observed under heterogeneous clouds.

\subsection{Cloud-height validation}
\label{sec:cloud-results}

The auxiliary stereo-height method targets cloud top, so Cloudnet CTH is the relevant reference. At Palaiseau, the \SI{4.01}{\kilo\metre}-square satellite window and centred 10-minute Cloudnet interval yield 506 valid pairs under cloudy conditions. The mean satellite height is \mbox{\SI{1.01}{\kilo\metre}} lower than the Cloudnet cloud top, with RMSE \mbox{\SI{2.90}{\kilo\metre}} and Pearson \(r=0.62\) (\(r^2=0.39\)). Table~\ref{tab:cloud-height-by-regime} reports the results for overcast, broken-cloud, and multi-layer conditions. Three clear-classified acquisitions with only one to three valid Cloudnet cloud-top samples in the reference interval are excluded from these statistics.

\begin{table}[!htbp]
\centering
\caption{Satellite cloud height against Palaiseau Cloudnet CTH under cloudy conditions, using a \SI{4.01}{\kilo\metre}-square satellite window and a centred 10-minute reference interval. Clear-classified acquisitions are excluded. Errors are in kilometres, with negative MBE indicating lower satellite estimates. Cloudnet heights are converted to heights above ground by subtracting the station altitude of \mbox{\SI{156}{\metre}, consistent with the stereo heights (Sect.~\ref{sec:matching}).} Uncertainties are one standard error from \mbox{10\,000} bootstrap resamples of the acquisitions in each row.}
\label{tab:cloud-height-by-regime}
\begin{tabular}{lrrrr}
\toprule
Regime & \(n\) & MBE & RMSE & \(r^2\)\\
\midrule
Overcast & 84 & $-$0.33 $\pm$ 0.20 & 1.90 $\pm$ 0.28 & 0.55 $\pm$ 0.13\\
Broken & 174 & $-$0.67 $\pm$ 0.19 & 2.59 $\pm$ 0.23 & 0.35 $\pm$ 0.07\\
Multi-layer & 248 & $-$1.48 $\pm$ 0.19 & 3.35 $\pm$ 0.18 & 0.29 $\pm$ 0.05\\
\midrule
All cloudy & 506 & $-$1.01 $\pm$ 0.12 & 2.90 $\pm$ 0.13 & 0.39 $\pm$ 0.04\\
\bottomrule
\end{tabular}
\end{table}

The negative bias is largest under multi-layer conditions. A single predicted height cannot represent separate cloud layers, and image brightness may favour an optically dominant layer below the highest detected cloud top. This is a plausible interpretation, not a demonstrated attribution of the error. Appendix~\ref{app:height} shows the regime scatter, error distributions, and window sensitivity. Increasing the window does not improve every regime monotonically.

\subsection{Two-station cloud-height contrast}
\label{sec:two-station-results}

\begin{figure}[!htbp]
\centering
\includegraphics[width=\textwidth]{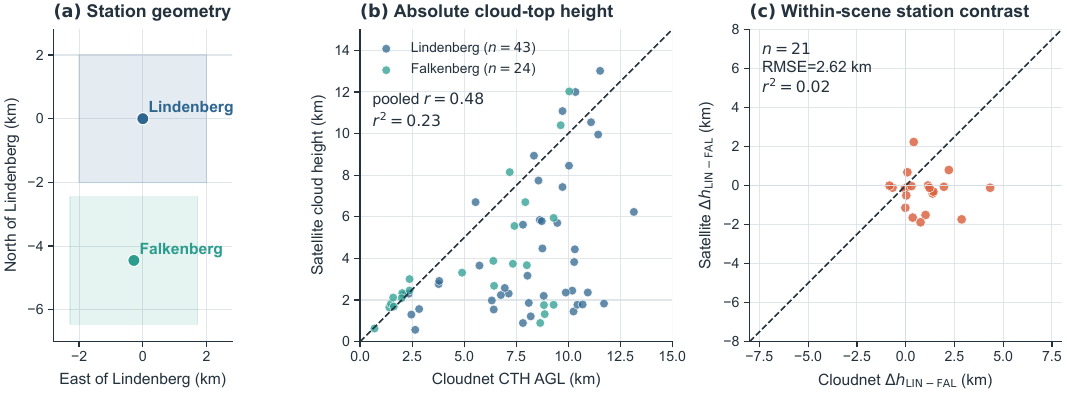}
\caption{Simultaneous two-station cloud-height test. (a) Non-overlapping \SI{4.01}{\kilo\metre}-square satellite windows around Lindenberg and Falkenberg. (b) Delivered satellite heights against reliable Cloudnet CTH above ground level, with pooled Pearson correlation. (c) Within-scene Lindenberg-minus-Falkenberg height differences for the 21 paired scenes. The diagonal denotes a perfectly reproduced height contrast, whereas a horizontal cluster near zero indicates little retrieved contrast even when the observed cloud tops differ.}
\label{fig:two-station-cth}
\end{figure}

The separate Lindenberg--Falkenberg comparison uses the same satellite window size and contains 43 Lindenberg and 24 Falkenberg pairs. MBE and RMSE are respectively \SI{-3.70}{\kilo\metre} and \SI{4.92}{\kilo\metre} at Lindenberg, and \SI{-1.93}{\kilo\metre} and \SI{3.54}{\kilo\metre} at Falkenberg. Pearson correlation across these two stations is 0.48 (Figure~\ref{fig:two-station-cth}b). Satellite heights are lower on average at both stations, but individual differences from Cloudnet vary widely.

Twenty-one acquisitions have valid observations at both stations. Panel~(c) compares the Lindenberg-minus-Falkenberg difference derived from each dataset. Every point represents one scene, not one station. A point on the diagonal would mean that the satellite reproduces the observed difference, including which station has the higher cloud top. Instead, satellite differences cluster near zero while Cloudnet differences span several kilometres. Contrast RMSE is \SI{2.62}{\kilo\metre}, \(r^2=0.02\), and the permutation-test probability is \(p=0.46\). There is no evidence of resolved station-to-station CTH contrast in this sample. Only five of the 13 scenes with an observed difference of at least \SI{0.5}{\kilo\metre} identify the higher station correctly. A centred 20-minute Cloudnet average gives the same qualitative conclusion (36 scenes, \(r^2<0.01\)).

\section{Discussion}
\label{sec:discussion}

HeLEOsat shows that a simple, physically interpretable cloud-index retrieval can turn LEO imagery into decametre-scale irradiance maps that resolve individual clouds and their shadows. Without site-specific tuning, it matches the CAMS Radiation Service at Palaiseau in RMSE and correlation on identical pairs, reaches {\(r=0.96\)} under overcast skies, and has an rRMSE below \mbox{\SI{10}{\percent}} under clear skies. At the PyrNet stations, which sample irradiance at the scale of individual pixels, it has a lower RMSE and a higher pooled correlation than CAMS, and in 12 of 47 scenes it reproduces the spatial pattern of measured irradiance with {\(r\geq0.5\)}. Low overcast cloud tops are located with a median error of about \mbox{\SI{0.1}{\kilo\metre}}. These results indicate that the retrieval captures cloud-shadow information that geostationary products average out. The remainder of this section examines what limits its interpretation at the finest scales.

The purpose of HeLEOsat is to extract spatial irradiance information from infrequent high-resolution observation acquired by LEO satellites. The Palaiseau comparison tests how well it follows irradiance changes at one station across overpasses, whereas PyrNet tests whether it reproduces differences between stations within the same scene. Agreement across overpasses does not necessarily mean that individual cloud shadows are correctly located. Similarly, a small overall bias can hide overestimation in some scenes and underestimation in others. Although the output pixels are \SI{10}{\metre} wide, these results do not establish that irradiance differences between neighbouring pixels are accurate. The CAMS comparison illustrates this distinction. At Palaiseau, CAMS and HeLEOsat have statistically indistinguishable RMSE and correlation on identical pairs, and CAMS has the smaller bias because it does not overestimate overcast GHI. At Lindenberg, CAMS has larger errors, a lower pooled correlation, and almost no within-scene correlation, because its kilometre-scale pixels average the cloud field that the dense network resolves. Neither product yet reproduces the measured contrasts between stations.

The positive Palaiseau bias under overcast and multi-layer conditions is consistent with limitations of the empirical clearness mapping and cloud-height representation. The Heliosat-2 relation was not calibrated for the present Sentinel-2 blue-band index and shadow resampling. Under multi-layer cloud, one height cannot represent the separate displacement and attenuation of each layer. Changes in vegetation, snow cover, aerosols, and haze may also alter the reflectance values used to calculate the cloud index, even when cloud conditions are unchanged. The present comparison cannot determine how much each factor contributes to the irradiance errors. Assessing these effects would require separate tests under the relevant surface and atmospheric conditions.

Three-dimensional radiation further limits a local attenuation model. In cloud shadows and under overcast sky, measured GHI can be dominated by diffuse radiation. Horizontal transport redistributes that radiation, smooths surface irradiance variations, and can enhance irradiance near sunlit cloud edges \citep{Witthuhn2026}. Three-dimensional radiative-transfer simulations of shallow cumulus fields show that an independent-pixel retrieval, which places each shadow directly below its cloud, cannot capture the displacement of cloud shadows, assigns near-clear-sky GHI to shaded pixels, and misses irradiance enhancement near clouds. These three-dimensional errors dominate the RMSE at resolutions finer than about 2 to \mbox{\SI{6}{\kilo\metre}} \mbox{\citep{Wiltink2026}}. This supports the explicit projection of cloud attenuation to the surface shadow in HeLEOsat, which becomes essential at decametre resolution. A geometric projection, however, corrects only the position of the direct-beam shadow. It represents neither the diffuse irradiance within shadows, about a quarter of clear-sky GHI in those simulations, nor the enhancement of up to about \mbox{\SI{15}{\percent}} above clear sky in sunlit pixels near clouds \mbox{\citep{Wiltink2026}}. HeLEOsat instead multiplies a clear-sky field by a local empirical factor. It neither separates direct and diffuse components nor transports diffuse energy horizontally. This can contribute to overestimation in some shadowed regions, missing enhancement in illuminated regions, and excess fine-scale variability. It is relevant beyond sharp cloud edges, including overcast conditions. The present GHI-only comparison does not uniquely separate these radiative effects from geometric and sampling errors. PyrNet uncertainty contributes to station scatter, but does not explain the structural clear-sky ceiling of the retrieval.

The numerical shadow implementation is an additional limitation. Inverse resampling assigns each ground pixel the cloud index of a single source location. It therefore neither combines the attenuation of overlapping shadows nor accounts for clouds hidden behind other clouds. Moreover, the Palaiseau outputs apply a final zero-height mask that is absent from the Lindenberg outputs. At cloud edges, this can suppress attenuation at a displaced shadow location. Palaiseau also uses additional height smoothing on the coarse displacement grid. Consequently, differences between the two validation datasets cannot be attributed solely to station sampling or cloud physics. Their quantitative results apply to the stated numerical settings, not to a controlled comparison of identical discretizations. A consistent forward-projection implementation is a priority for further development.

Cloud-height agreement also depends on the reference being compared. A \SI{4}{\kilo\metre} cloudy-area mean and a vertically pointing Cloudnet observation are not the same physical quantity. The station-column contrast test reduces common scene bias but does not remove representativeness differences. All heights are compared above ground level. The large scatter and weak within-scene contrast preclude treating these maps as a validated local CTH field.

Temporal matching uses the actual tile acquisition metadata, but that time is an average over the relevant pixels. Subsecond nearest-neighbour selection of PyrNet samples cannot remove residual pixel-exposure timing uncertainty. Likewise, the selected CAMS value is a 15-minute mean, not an instantaneous clear-sky estimate. A future implementation could reconstruct clear-sky irradiance at the exact local exposure time using solar geometry and atmospheric inputs, while preserving the interval-integrated CAMS constraint. Reference averaging reduces mismatch but also removes the irradiance extremes the high-resolution retrieval is intended to resolve.

The variability diagnostics in Appendices~\ref{app:spectra} and~\ref{app:taylor} provide a further caution. On the restricted shared frequency band, paired satellite spectra are flatter than BSRN spectra, although the result depends on the advection approximation and the limited band. Cloudnet-wind paths give a median time-series correlation of 0.35. Optimizing against the same observations raises it to 0.68, but is not an out-of-sample result. Model winds at cloud-base height need not equal the motion of the optically dominant cloud layer. No independent satellite cloud-motion-vector check was performed, so the improved path alignment cannot be attributed uniquely to an erroneous wind direction.

Finally, the sampling is concentrated near the fixed local overpass time of the mission. The Palaiseau GHI record overlaps only 2021--2022, and the PyrNet comparison contains 47 campaign overpasses. Relative errors aid interpretation of the relatively high daytime irradiance but do not make these samples equivalent to full-day Heliosat evaluations. Combining LEO missions may add observations, although several sun-synchronous missions still sample similar morning hours. Extension to other sensors therefore requires both radiometric adaptation and explicit assessment of temporal coverage.

None of these limitations appears intrinsic to the approach. Each corresponds to a component that can be improved independently, namely the clearness mapping, the cloud-height input, the shadow projection, and the radiative model, and the evaluation framework developed here can quantify the effect of each improvement. The same retrieval can be applied to the growing archives of Sentinel-2 and Landsat imagery, and to future high-resolution missions, wherever a reflectance archive and cloud heights are available. Combined with the frequent sampling of geostationary satellites and all-sky imagers, it offers a route towards high-resolution irradiance maps that are continuous in time and detailed enough to resolve the shading of individual solar plants.

\section{Conclusions}
\label{sec:conclusions}

This study presents, to our knowledge, the first method to derive surface solar irradiance maps from LEO imagery that explicitly represent individual clouds and their shadows at decametre scale, a scale between the point measurements of pyranometers and the kilometre-scale grids of geostationary products. HeLEOsat adapts the Heliosat cloud-index principle to decametre-scale pixels. For each overpass, it normalizes Sentinel-2 blue-band reflectance into a cloud index, retains stereo cloud heights within a neural-network cloud mask, uses solar--satellite geometry to relocate cloud attenuation from the apparent cloud position to the surface shadow, and converts the resulting shadow index to GHI through an empirical clearness mapping applied to CAMS clear-sky irradiance. The Sentinel-2 implementation produces GHI maps on a \mbox{\SI{10}{\metre}} grid. We evaluated it against a BSRN station over several years, against a dense pyranometer network at native resolution, and against Cloudnet cloud heights.

At Palaiseau, a \mbox{\SI{50}{\metre}}-square satellite footprint and a centred 10-minute BSRN reference give RMSE \mbox{\SI{112.3}{\watt\per\metre\squared}} (\mbox{\SI{25.0}{\percent}}), MBE \mbox{\SI{47.1}{\watt\per\metre\squared}}, and {\(r=0.94\)} across 290 overpasses. Errors are smallest under clear skies (rRMSE \mbox{\SI{9.8}{\percent}}) and largest under overcast and multi-layer cloud, where the retrieval systematically overestimates GHI. For context, Heliosat-4 15-minute estimates at the same station give RMSE \mbox{\SI{88}{\watt\per\metre\squared}} (\mbox{\SI{31}{\percent}}) and {\(r=0.94\)} \mbox{\citep{Qu2017}}, and a region-adapted Heliosat-2 retrieval from sub-kilometre Fengyun-4A imagery gives hourly RMSE \mbox{\SI{131.1}{\watt\per\metre\squared}} (\mbox{\SI{32}{\percent}}) \mbox{\citep{Huang2023}}. These comparisons are indicative only, because periods, sample sizes, averaging intervals, and the time of day differ. In particular, HeLEOsat samples late-morning overpasses with higher mean irradiance. They nevertheless show that, when the comparison is between overpasses at one station, HeLEOsat has errors of the same order as established geostationary retrievals, without site-specific tuning, at a sampling two orders of magnitude finer. Its absolute RMSE is larger than that of Heliosat-4 at Palaiseau, and the positive bias under thick cloud is its clearest quantitative deficiency. A direct comparison on identical pairs refines this picture. At Palaiseau, CAMS all-sky GHI gives MBE \mbox{\SI{0.8}{\watt\per\metre\squared}}, RMSE \mbox{\SI{106.0}{\watt\per\metre\squared}} (\mbox{\SI{23.6}{\percent}}), and {\(r=0.93\)}. The RMSE and correlation of HeLEOsat do not differ significantly from those of CAMS, but its bias is larger, particularly under overcast skies.

The native-pixel PyrNet comparison highlights the main limitation of the present approach. It gives pooled RMSE \mbox{\SI{191.4}{\watt\per\metre\squared}} (\mbox{\SI{29.8}{\percent}}) but a median within-scene correlation of only 0.36, and its small pooled bias results from compensating scene biases. CAMS performs worse on the same pairs, with RMSE \mbox{\SI{259.2}{\watt\per\metre\squared}} (\mbox{\SI{40.4}{\percent}}), pooled correlation 0.68, and median within-scene correlation 0.08. Retrieved heights generally fall below Cloudnet cloud tops, especially under multi-layer cloud, the simultaneous Lindenberg--Falkenberg height contrast is not resolved, and the clearness mapping reproduces neither the darkest shadows nor cloud-enhancement events. HeLEOsat therefore follows irradiance changes between overpasses well, but does not yet deliver reliable irradiance contrasts between locations a few hundred metres to a few kilometres apart.

For photovoltaic applications, this distinction matters. Accuracy between overpasses is relevant to regional resource assessment and to checking the irradiance level of other products, and here HeLEOsat is comparable to existing satellite methods. Applications motivated by decametre resolution, such as identifying which plants or parts of a distribution grid are shaded, ramp detection, or validating spatial irradiance forecasts, require accurate within-scene contrasts, which are not yet achieved. The nominal \mbox{\SI{10}{\metre}} grid should not be equated with \mbox{\SI{10}{\metre}} accuracy. The evaluation framework, which separates agreement between overpasses from agreement within scenes, applies to any high-resolution irradiance product, including maps derived from all-sky imagers.

Several research directions follow from these limitations:
\begin{itemize}
\item {\textit{Geometry and timing.}} A forward cloud-to-ground projection that handles overlapping clouds and occlusion, implemented consistently across sites, would allow a controlled assessment of shadow placement. Clear-sky irradiance could also be computed at the exact local exposure time while retaining the interval-integrated CAMS constraint.
\item {\textit{Cloud height.}} Multi-layer scenes require several heights or an effective radiative height, and per-pixel height uncertainty should be propagated to shadow positions.
\item {\textit{Clearness mapping.}} Recalibrating the Heliosat-2 relation for the Sentinel-2 blue-band index, as done for Fengyun-4A by \mbox{\citet{Huang2023}}, or learning it with spatial context from multispectral patches \mbox{\citep{Becquet2026}}, could reduce the overcast bias and recover the darkest shadows. Dense networks such as PyrNet provide suitable training and test data.
\item {\textit{Three-dimensional radiation.}} Separating direct and diffuse components, and redistributing diffuse radiation horizontally, for example with kernels informed by three-dimensional radiative-transfer simulations or dense-network observations \mbox{\citep{Witthuhn2026}}, is necessary to represent cloud-edge enhancement and the smoothing of irradiance in shadows.
\item {\textit{Broader evaluation and other sensors.}} Additional BSRN stations in other climates, winter and snow-covered conditions, further dense-network campaigns, and all-sky imager irradiance maps would test whether the conclusions generalize beyond two mid-latitude sites. Landsat and other optical missions could increase the number of overpasses, each with its own radiometric adaptation and validation.
\end{itemize}

Despite their sparse cadence, LEO snapshots can provide spatial constraints that no current observing system offers. They can serve as reference fields for the super-resolution of geostationary irradiance products, for validating all-sky imager irradiance maps between pyranometer locations \mbox{\citep{Blum2022, Schmidt2025}}, and as training targets for deep-learning models that predict irradiance maps from sky images \mbox{\citep{Paletta2022, Nie2024}}. Combining such spatial observations with frequent all-sky imager measurements or geostationary products is a route toward continuous high-resolution irradiance mapping and short-term regional solar forecasting. Benchmark datasets such as SolarBench \mbox{\citep{nie_solarbench_2026}} offer a framework to test their value in diverse climate conditions. HeLEOsat provides a physically interpretable, systematically evaluated starting point for this work, together with a quantitative account of the accuracy limits that such applications must address.

\appendix
\section{Implementation details}
\label{app:implementation}

\subsection{Radiometry and timing}

Level-1C digital numbers {\(D\)} are converted to reflectance as {\(\rho=(D+a)/Q\)}, with the additive offset {\(a\)} and quantification factor {\(Q\)} read from the product metadata \mbox{\citep{S2Processing}}. All Palaiseau and Lindenberg products use {\(a=-1000\)} and {\(Q=10000\)}, so the offset cancels in the cloud index of Eq.~(\ref{eq:cloud-index}). Zero-valued pixels are treated as no-data.

Ground observations are matched to the tile sensing time (\mbox{\texttt{SENSING\_TIME}} in \mbox{\texttt{MTD\_TL.xml}}). The Sentinel-2 specification defines this time as an average over the relevant pixels \mbox{\citep{S2PSD}}, not as the exposure time at each station. Station coordinates are transformed to UTM zones 31N (Palaiseau) and 33N (Lindenberg and Falkenberg), and square windows are centred on the pixel containing the station.

\subsection{Cloud mask, clear-sky irradiance, and shadow resampling}

SEnSeIv2 class probabilities are averaged over \mbox{\SI{100}{\metre}} cells before the most probable class is selected. Thin and thick cloud are both retained in the mask.

The CAMS clear-sky field is the 15-minute interval nearest to the tile sensing time, without temporal interpolation, and is interpolated bilinearly to the satellite grid. For the all-sky comparison, 1-minute CAMS GHI is averaged over the centred 10-minute BSRN window at Palaiseau and taken from the interval containing the overpass at each PyrNet station. These 1-minute values are derived from 15-minute Meteosat images and do not resolve faster variability.

Cloud heights are assigned to the satellite grid as the mean of the three nearest samples. Gaps within the cloud mask are filled from nearby estimates, and non-cloud pixels are set to zero. The shadow displacement is computed on a \mbox{\SI{40}{\metre}} grid with scene-mean solar and viewing angles. The cloud index is sampled bilinearly at the displaced coordinates and interpolated back to the \mbox{\SI{10}{\metre}} grid. The Palaiseau products additionally smooth the coarse height field with a \mbox{\SI{400}{\metre}} Gaussian kernel and set SI to zero where the height is zero. The Lindenberg products omit both steps.

\section{Residual and cloud-height diagnostics}
\label{app:height}
\label{sec:cloud-detection}

\begin{figure}[!htbp]
\centering
\includegraphics[width=0.75\textwidth]{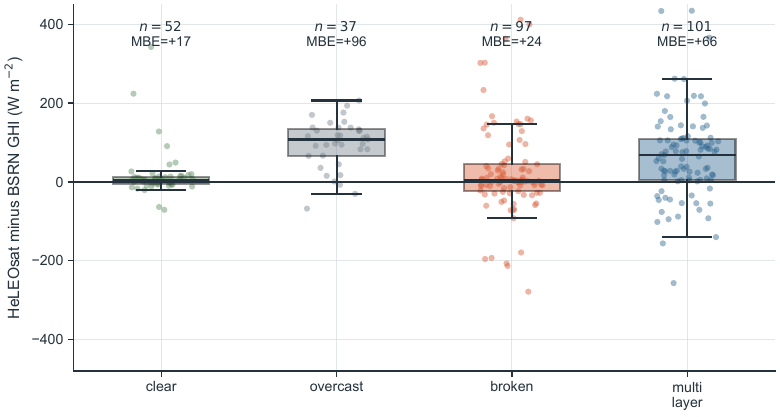}
\caption{HeLEOsat-minus-BSRN GHI residual distributions for the \SI{50}{\metre}-square/10-minute Palaiseau comparison, by Cloudnet regime.}
\label{fig:ghi-residuals}
\end{figure}

\begin{figure}[!htbp]
\centering
\includegraphics[width=\textwidth]{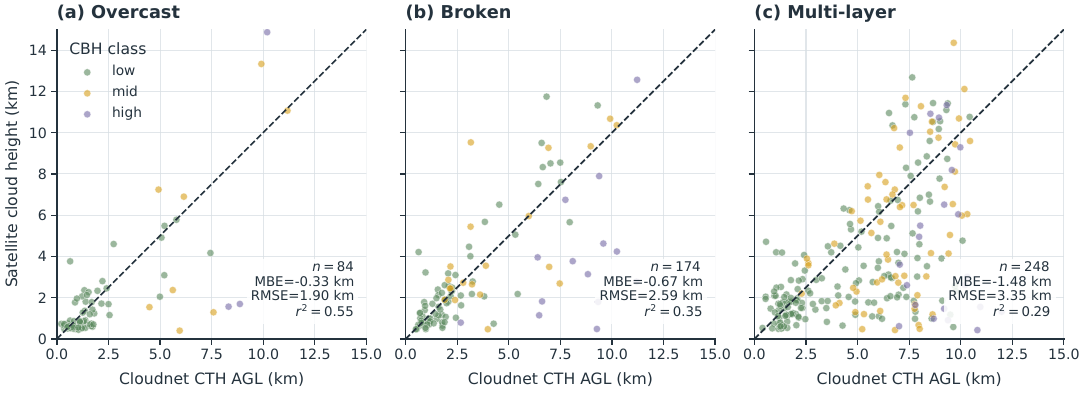}
\caption{Satellite height against Palaiseau Cloudnet CTH for the three cloudy regimes, coloured by central cloud-base-height class. Low, middle, and high classes correspond to cloud bases below \SI{2}{\kilo\metre}, between \SI{2}{\kilo\metre} and \SI{6}{\kilo\metre}, and above \SI{6}{\kilo\metre}, respectively. The plots use the same 506 cloudy cases as Table~\ref{tab:cloud-height-by-regime}.}
\label{fig:cloud-height-regime}
\end{figure}

\begin{figure}[!htbp]
\centering
\includegraphics[width=0.72\textwidth]{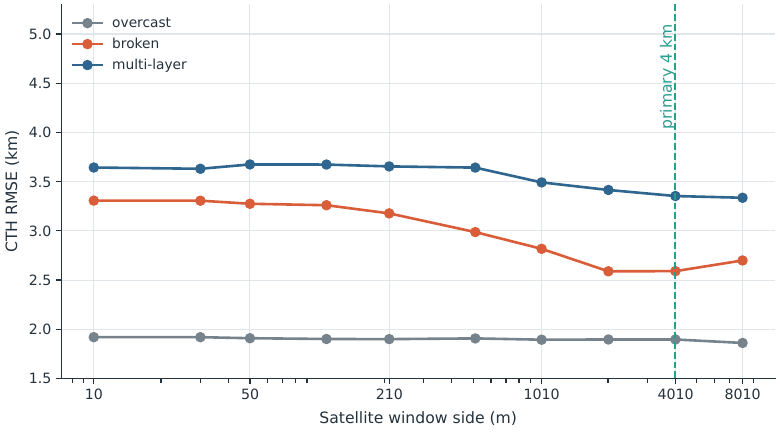}
\caption{Cloud-height RMSE versus square satellite footprint side length for a fixed centred 10-minute Cloudnet CTH reference. Averaging effects are regime-dependent\rev{, and} the fixed \SI{4.01}{\kilo\metre} comparison is not claimed to optimize all regimes.}
\label{fig:cloud-height-scale}
\end{figure}

\begin{figure}[!htbp]
\centering
\includegraphics[width=\textwidth]{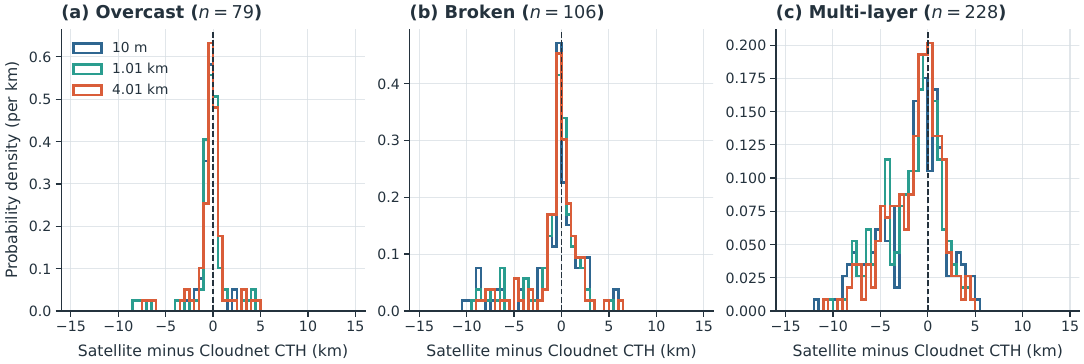}
\caption{Palaiseau satellite-minus-Cloudnet cloud-top-height error distributions at three spatial matching scales, using the same complete set of valid acquisitions within each regime for all displayed scales. The vertical line indicates zero error. These are distributions of individual errors, not distributions of RMSE.}
\label{fig:height-errors}
\end{figure}

Figure~\ref{fig:ghi-residuals} shows the Palaiseau GHI residuals by regime, and Figure~\ref{fig:cloud-height-regime} shows the cloud-height pairs coloured by cloud-base class. Figure~\ref{fig:cloud-height-scale} shows that the height RMSE has no common optimum averaging scale across regimes, and Figure~\ref{fig:height-errors} shows the error distributions behind the RMSE values.

For cloud occurrence, a positive satellite height at the station pixel is compared with a valid Cloudnet cloud base. The probability of detection is 0.90, 0.78, and 0.70 for low, middle, and high cloud bases. The false-alarm ratio is 0.19, and the Heidke skill score is 0.58, or 0.60 for a \mbox{\SI{50}{\metre}}-square area.

\section{Paired spectral comparison}
\label{app:spectra}
\label{sec:spectral-degradation}

The satellite spectrum is computed in a \mbox{\SI{2.56}{\kilo\metre}}-square window centred on Palaiseau, after removing the mean and applying a two-dimensional Hann taper. The azimuthally averaged one-dimensional spectrum {\(E(k)\)} is mapped to frequency with the Taylor hypothesis, using the Cloudnet model wind speed {\(|v_c|\)} at cloud-base height (\mbox{\SI{1000}{\metre}} for clear cases), so that {\(f=k|v_c|\)} and {\(P(f)=E(f/|v_c|)/|v_c|\)}.

BSRN spectra use a centred 60-minute interval of 1-minute data and the Welch method \mbox{\citep{Welch1967}}. Only acquisitions with complete ground data and spectral support over the whole fit interval, \mbox{\SIrange{4e-3}{8.33e-3}{\hertz}}, are retained, and the same acquisitions enter both aggregates. Spectra are normalized by their geometric-mean power in this interval, which does not change the fitted slopes.

\begin{table}[!htbp]
\centering
\caption{Slopes of paired aggregate spectra on the common resolved frequency interval. Each row uses the same acquisitions for satellite and BSRN. The speed is the median scene advection speed.}
\label{tab:psd-slopes-regime}
\begin{tabular}{lrrrr}
\toprule
Regime & \(n\) & Speed (\si{\metre\per\second}) & Satellite slope & BSRN slope\\
\midrule
Clear & 52 & 6.6 & -1.68 & -2.55\\
Overcast & 33 & 6.5 & -1.39 & -2.38\\
Broken & 82 & 7.4 & -1.83 & -2.18\\
Multi-layer & 92 & 9.2 & -0.80 & -2.35\\
\bottomrule
\end{tabular}
\end{table}

\begin{figure}[!htbp]
\centering
\includegraphics[width=\textwidth]{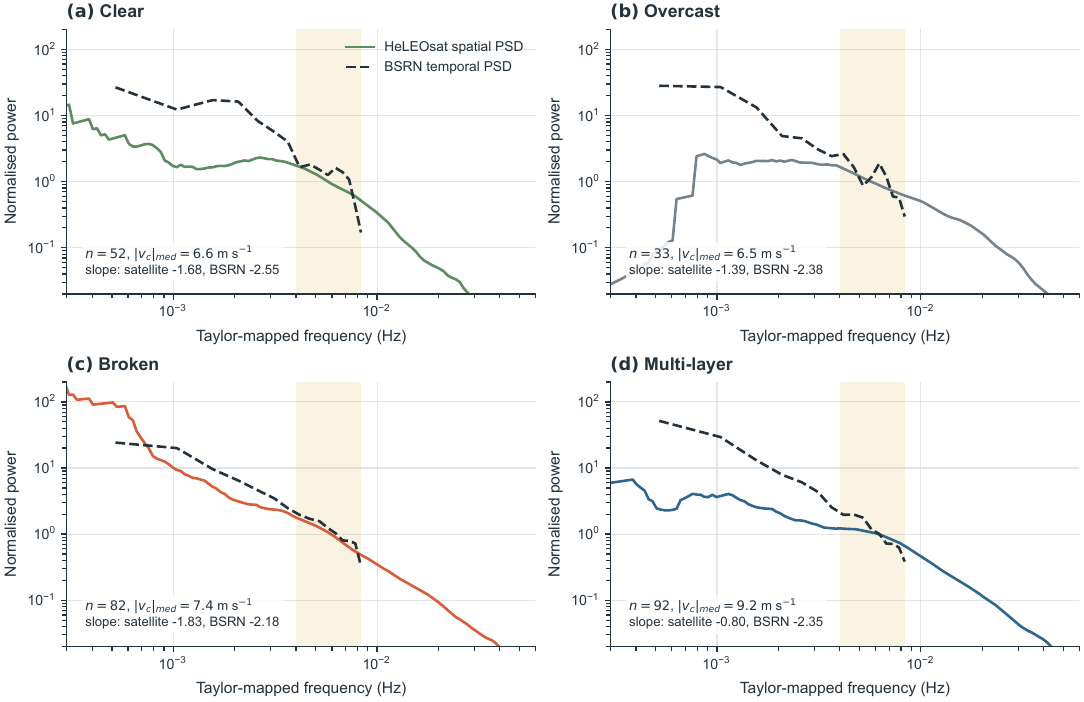}
\caption{Normalized satellite (solid) and BSRN (dashed) power spectral densities from matched acquisitions, by cloud regime. The shaded region is the shared fit interval. Wind is applied separately to each scene before aggregation. The counts refer to complete, paired, frequency-supported observations.}
\label{fig:psd-overlay}
\end{figure}

The satellite spectra are flatter than the BSRN spectra on this interval (Table~\ref{tab:psd-slopes-regime} and Figure~\ref{fig:psd-overlay}), least for broken cloud and most for multi-layer cloud. This indicates relatively more high-frequency power under the frozen-advection approximation, not a turbulence exponent.

\section{Taylor path reconstruction}
\label{app:taylor}

Under a frozen pattern advected at velocity \(\mathbf v_c\), the air column arriving at the station at time \(t_0+\tau\) was at \(\mathbf x_0-\mathbf v_c\tau\) in the snapshot. The synthetic series is therefore
\begin{equation}
 I_{\mathrm{synth}}(t_0+\tau)=I_{\mathrm{sat}}(\mathbf x_0-\mathbf v_c\tau),
 \label{eq:synth}
\end{equation}
sampled every 30 seconds within {\(\pm\mbox{\SI{30}{\minute}}\)}, assuming no cloud evolution during advection. The optimized path searches speeds of \mbox{\SIrange{0.5}{20}{\metre\per\second}} and directions in \mbox{\SI{10}{\degree}} steps for the highest correlation with the BSRN series, without amplitude rescaling and excluding nearly constant synthetic series.

\begin{figure}[!htbp]
\centering
\includegraphics[width=\textwidth]{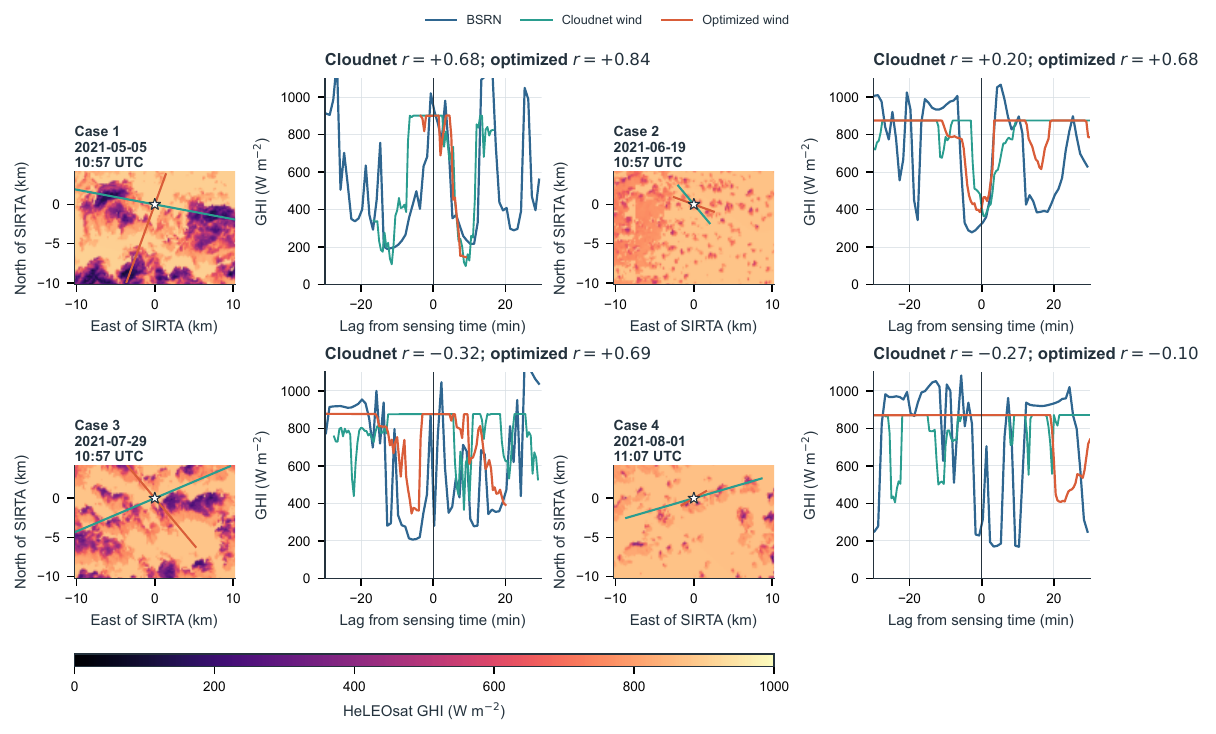}
\caption{Taylor reconstruction for broken-cloud acquisitions 1--4. Maps show the Cloudnet-wind path (teal), optimized path (orange), and station (star). Adjacent panels compare the BSRN series (blue) with both unscaled synthetic series. Paths meet at the station at the acquisition time. Optimization is performed on the same observations shown and therefore measures in-sample alignment only.}
\label{fig:taylor-reconstruction}
\end{figure}

Across the eight selected broken-cloud cases, Cloudnet-wind paths give median Pearson \(r=0.35\), ranging from -0.32 to 0.71, and median RMSE \SI{275}{\watt\per\metre\squared}. In-sample path optimization gives median \(r=0.68\), ranging from -0.10 to 0.93, and median RMSE \SI{196}{\watt\per\metre\squared}. The cases in Figure~\ref{fig:taylor-reconstruction} illustrate both successful and unsuccessful alignment. Optimized correlations are not forecast scores.

\begin{figure}[!htbp]
\centering
\includegraphics[width=\textwidth]{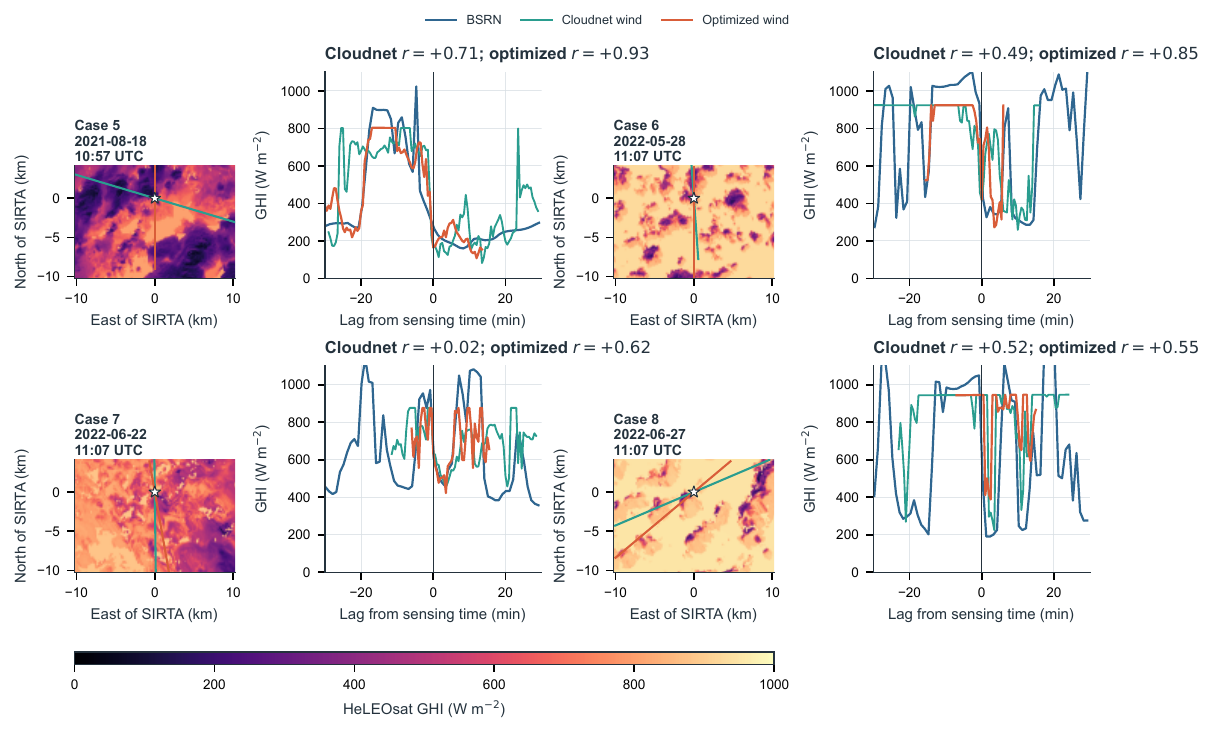}
\caption{Taylor reconstruction for broken-cloud acquisitions 5--8, using the same paths, colours, and in-sample optimization as Figure~\ref{fig:taylor-reconstruction}.}
\label{fig:taylor-reconstruction-more}
\end{figure}

\section{PyrNet scene-level sensitivity}
\label{app:network}

\begin{figure}[!htbp]
\centering
\includegraphics[width=\textwidth]{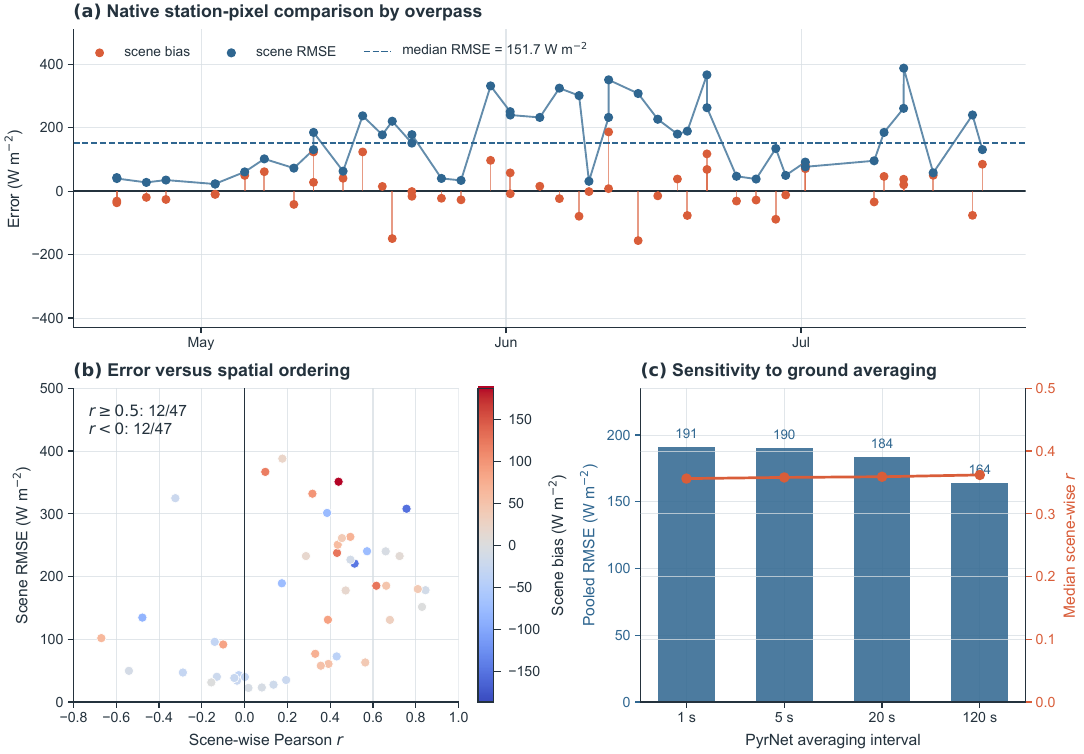}
\caption{PyrNet scene-level diagnostics. (a) Bias and RMSE by overpass using native station pixels and nearest ground samples. (b) Scene RMSE against within-scene Pearson correlation, coloured by signed bias. (c) Sensitivity to averaging the ground observations. The nearest-sample comparison is the primary result.}
\label{fig:pyrnet-network}
\end{figure}

The mean of scene biases is \SI{8.7}{\watt\per\metre\squared}, but mean absolute scene bias is \SI{52.0}{\watt\per\metre\squared}. Figure~\ref{fig:pyrnet-network} shows how compensating scene errors coexist with limited within-scene correlation. Averaging PyrNet over 120 seconds reduces pooled RMSE from \SI{191.4}{\watt\per\metre\squared} to \SI{164.2}{\watt\per\metre\squared}, while the median scene correlation remains 0.36. This is sensitivity to smoothing the measured target, not improved satellite retrieval skill.

\noappendix

\section*{Code availability}
\label{sec:code-availability}

The code is available from the corresponding author upon request.

\section*{Data availability}
\label{sec:data-availability}

Sentinel-2 Level-1C data are available through the Copernicus Data Space. CAMS Radiation Service data are available through the Copernicus Atmosphere Data Store. BSRN data are available through the BSRN data archive subject to its data-use terms. Cloudnet products are available through the Cloudnet data portal. The preliminary 2026 C3SAR PyrNet data are available from TROPOS subject to the campaign data policy. Derived HeLEOsat GeoTIFFs and supporting validation tables are available from the corresponding author upon reasonable request.

\section*{Author contributions}
\label{sec:author-contributions}

LVN designed and implemented the processing workflow, performed experiments, analysed results, and drafted the manuscript. MA and JG contributed to validation, figure preparation, and manuscript drafting. QP co-designed the workflow and contributed to interpretation and writing. PN, MvG, and AM advised the research and contributed to interpretation and editing. JH contributed PyrNet expertise, evaluation of the network comparison, and manuscript revision.

\section*{Competing interests}
\label{sec:competing-interests}

The authors declare that they have no conflict of interest.

\section*{Acknowledgements}
\label{sec:acknowledgements}

The authors acknowledge the use of computational resources of the DelftBlue supercomputer, provided by Delft High Performance Computing Centre (https://www.tudelft.nl/dhpc). The authors acknowledge the ESA $\Phi$-lab and Climate Office for support during the research. The authors thank the Asterisk team for providing cloud-height software and support during the research. The authors thank Jonas Witthuhn and TROPOS for providing the preliminary C3SAR PyrNet data and scene-level comparison material. The authors are responsible for verifying the analyses and the final manuscript.

\section*{Financial support}
\label{sec:financial-support}

This work used computational resources provided by DelftBlue.

\FloatBarrier
\bibliographystyle{copernicus}
\bibliography{references}

\end{document}